\pdfoutput=1
\documentclass{article}
\usepackage{iclr2027_conference,times}
\iclrfinalcopy
\usepackage[T1]{fontenc}
\usepackage{amsmath,amssymb,amsthm,array,booktabs,float,graphicx,hyperref,microtype,url,xcolor,wrapfig}
\usepackage[shortlabels]{enumitem}
\hypersetup{hidelinks,pdftitle={SpecRouter: Reusable Payoff Prediction for Cost-Aware Speculative Decoding},pdfauthor={Shrenik Bhansali, Kumar Gaurav, Amol Ambardekar, Saptarshi Mitra, Karthik Vijayan, Larry Heck}}
\newtheorem{proposition}{Proposition}
\title{SpecRouter: Reusable Payoff Prediction\\for Cost-Aware Speculative Decoding}
\author{Shrenik Bhansali\textsuperscript{1}\thanks{Correspondence to: \texttt{sbhansali8@ece.gatech.edu}}\quad Kumar Gaurav\textsuperscript{2}\quad Amol Ambardekar\textsuperscript{2}\\
\textbf{Saptarshi Mitra\textsuperscript{3}\quad Karthik Vijayan\textsuperscript{2}\quad Larry Heck\textsuperscript{1}}\\[2pt]
\textnormal{\textsuperscript{1}Georgia Institute of Technology\quad \textsuperscript{2}Microsoft\quad \textsuperscript{3}University of California, Irvine}}
\newcommand{\method}{SpecRouter}
\newcommand{\slocell}[4]{\begin{tabular}[c]{@{}r@{}}#1 ($B{=}#2$)\\{}[#3, #4]\end{tabular}}
\begin{document}
\maketitle
\lhead{Preprint}

\begin{abstract}
Speculative decoding can obtain draft tokens in very different ways---copying from the context, n-gram lookup, a small draft model, or a learned tree drafter---and which drafter is fastest depends both on the text being generated and on the hardware and batch size that execute it. We introduce \method{}, which separates these two factors. A 0.58M-parameter predictor reads the target model's hidden state and estimates how many tokens each drafter would commit; a separately calibrated cost model prices each drafter on the current hardware; only the drafter with the lowest predicted cost per committed token runs. The predictor needs no exploration to train: with deterministic drafters and greedy verification, the output is the same whichever drafter runs, so every drafter's committed length at every prefix can be computed exactly offline; under speculative sampling, its expectation follows in closed form from one target pass. We evaluate on sixteen workloads with 100 held-out requests each. Averaged over workloads, \method{} speeds up decoding by $2.75\times$ on Llama-3.1-8B and $2.95\times$ on Qwen3-8B, which is 30\% and 27\% higher than the speedup of EAGLE-3, the strongest fixed drafter; with every drafter tuned on validation data, its margin over tuned EAGLE-3 is 27.5\% and 24.2\%. It also exceeds the best fixed drafter chosen separately for each workload in hindsight, and its gains hold under sampling, with thinking mode enabled, and on Qwen3-32B and Llama-3.3-70B targets. Comparing costs explicitly is the largest single source of this gain. \method{} also outperforms online methods that learn drafter choice during generation, reaching $4.16\times$ versus $3.79\times$ on a pool of domain-specialized drafters. A single predictor, never retrained, is the fastest policy in a deployment campaign on A40 and H200 GPUs at batch sizes 1, 4, and 16; only its cost model is recalibrated, and in batched serving it meets every latency target that any fixed policy meets, which no single fixed policy does.
\end{abstract}

\section{Introduction}
Speculative decoding accelerates autoregressive generation by drafting tokens cheaply and verifying them in one target pass \citep{leviathan2023speculative}. Drafts can come from a standalone language model, a learned tree drafter such as EAGLE, or text copied from the prompt and the generated prefix \citep{li2024eagle,li2025eagle3,he2024rest,hu2024sam}. We call each such proposal mechanism in a fixed configuration, or target-only decoding, an \emph{action}. Actions exploit different regularities: copying commits long spans when text repeats, while neural drafters handle new text but pay for every proposal. The fastest action changes across workloads and within a single generation (Appendix~\ref{app:traces}), and it also depends on what each action costs to run.

\begin{figure}[t]
\centering
\includegraphics[width=\linewidth]{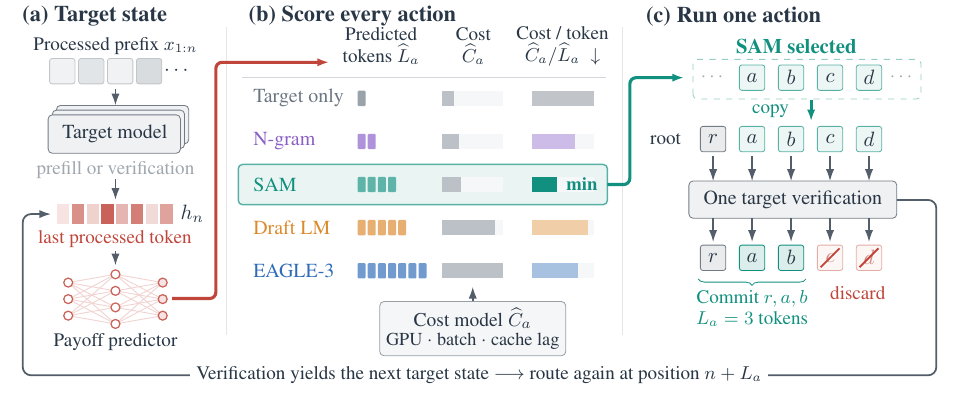}
\caption{\textbf{\method{} scores every action and runs one.} (a)~A small predictor maps the target's hidden state $h_n$ to predicted committed tokens for every action. (b)~A separately calibrated cost model prices each action, and the router picks the lowest predicted cost per committed token. (c)~Only that action proposes; one target pass verifies it and yields the next state. Bars and tokens are illustrative.}
\label{fig:method}
\end{figure}

Choosing an action therefore requires two kinds of knowledge that vary for different reasons. The \emph{payoff} of an action---the number of tokens verification would commit if it proposed now---depends on the continuation. Inside a copied span SAM commits long runs, while in new text EAGLE-3 commits more. An action's \emph{cost}---the time to propose, verify, and maintain state---depends on the hardware, the batch, and the cache state: at larger batch sizes, verifying a tree of drafted tokens is no longer nearly free. Existing selectors either switch between copying and a neural drafter with a threshold (SuffixDecoding, \citealp{oliaro2025suffixdecoding}; HVD, \citealp{su2026hvd}) or learn drafter choice online from verification feedback (BanditSpec, \citealp{hou2025banditspec}; HedgeSpec, \citealp{liu2026notabandit}). We ask a different question: can every action's payoff be predicted once from the target's hidden state, and then priced separately wherever the model is deployed?

The answer rests on a simple observation: committed tokens can be computed exactly offline, without exploration. With deterministic proposals and greedy verification, the target's output is the same whichever action runs, so at every prefix of a training generation we can evaluate every action and record how many tokens it would commit (Proposition~\ref{prop:labels}); under speculative sampling, the expected number follows in closed form from one target pass (Proposition~\ref{prop:sampling}). Verified trajectories already supply counterfactual feedback for online drafter selection and replay labels for cache verification \citep{liu2026notabandit,su2026hvd}; we use the property in its strongest form, as a complete label vector for supervised learning. \method{} trains a compact predictor on these labels. It reads the hidden state the target has already computed and estimates the committed tokens of every action in the pool---n-gram lookup, SAM copying, a standalone draft model, EAGLE-3, and target-only decoding. A separate cost model estimates each action's execution time in the current deployment, and only the action with the lowest predicted cost per committed token proposes (Figure~\ref{fig:method}).

Our contributions are:
\begin{enumerate}
\item \textbf{Exact offline supervision for every drafter.} Under deterministic proposals, every action's committed tokens at every prefix are an exact offline label under greedy verification (Proposition~\ref{prop:labels}), and their expectation is exact under speculative sampling (Proposition~\ref{prop:sampling}). Routing across drafter families therefore becomes supervised learning, with no exploration while serving, and a new drafter joins the pool with its labels, one output head, and a cost (Section~\ref{sec:method}).
\item \textbf{Separating payoff from cost.} An action's payoff---the tokens it would commit---depends on the continuation; its cost depends on the deployment. Keeping the two apart lets one payoff predictor serve every deployment we tested: a single checkpoint, never retrained, is the fastest policy in the deployment campaign on A40 and H200 GPUs at batch sizes 1, 4, and 16, and at batch size 16, recalibrating costs alone shifts the policy from EAGLE-3 to copying (Figure~\ref{fig:transfer}).
\item \textbf{Cost-aware routing that beats tuned hybrids and online selectors.} A 0.58M-parameter predictor over target hidden states, paired with a cost model, reaches $2.75\times$ on Llama-3.1-8B and $2.95\times$ on Qwen3-8B. The strongest threshold hybrid reaches $2.55\times$ and $2.85\times$. \method{} also exceeds the hindsight best fixed action on 15 of 16 Llama and 13 of 16 Qwen workloads (Tables~\ref{tab:main} and~\ref{tab:fullgrid}), and it beats HedgeSpec on HedgeSpec's own expert pool ($4.16\times$ versus $3.79\times$; Table~\ref{tab:online}). Explicit cost comparison is the largest single factor in this gain (Table~\ref{tab:drivers}). The gain persists with tuned drafters, under sampling and thinking mode, and on 32B and 70B targets (Tables~\ref{tab:main} and~\ref{tab:generality}).
\end{enumerate}

\section{Payoff, Cost, and Exact Counterfactual Labels}
\label{sec:formulation}
After the target has processed a prefix $x_{1:n}$, its logits determine the next greedy token $r=x_{n+1}$, which begins the next verification block, and its hidden state $h_n$ is available. An action $a$---a proposal mechanism in a fixed configuration, or target-only decoding---proposes a continuation after $r$. One target pass verifies $r$ and the proposal, committing $r$ together with the longest accepted prefix of the proposal. The number of committed tokens is the action's payoff, $L_a(x_{1:n})\geq1$; target-only decoding has $L=1$. Let $s$ denote the prefix together with execution state such as cache lag and batch composition, and let $C_a(s)$ be the time to propose, verify, and update state. The local objective is cost per committed token,
\begin{equation}
q_a(s)=\frac{C_a(s)}{L_a(x_{1:n})}.
\label{eq:objective}
\end{equation}
A long accepted draft is valuable only relative to the time needed to produce and verify it, so a short copied continuation can beat a longer neural proposal.

In general, an action reveals its committed tokens only after it has drafted and been verified, so the committed tokens of unselected actions are unobserved. Greedy verification removes this obstacle.

\begin{proposition}
\label{prop:labels}
Suppose verification accepts exactly the proposal tokens that agree with the target's greedy continuation, and that each action's proposal is a deterministic function of the committed prefix, with drafter state synchronized to that prefix before proposing. Then every routing policy generates the same output, the greedy continuation $y^\star$, and at every prefix of $y^\star$ each action's payoff is determined by $y^\star$ and the action alone.
\end{proposition}
\begin{proof}
Each block commits the target's greedy token $r$ followed by proposal tokens that agree with the greedy continuation, so each block extends a prefix of $y^\star$ by tokens of $y^\star$. By induction over blocks, every policy generates $y^\star$. At a prefix $y^\star_{1:n}$, the proposal of action $a$ is fixed by assumption, and its payoff is one plus the length of its longest agreement with $y^\star_{n+2:}$, which does not depend on the policy that reached the prefix.
\end{proof}

The proposition turns the estimation of committed tokens into supervised learning: a greedy generation per training request, with every action evaluated at each of its prefixes, yields the full vector $\mathbf L(x_{1:n})$, including actions a behavior policy would rarely select. It also separates committed tokens from execution history: a neural drafter's cache may lag because other actions were chosen, and catching up affects $C_a(s)$ but not $L_a$. Policies still reach different decision points and incur different maintenance costs, so minimizing Equation~\ref{eq:objective} at each decision is a local rule rather than a sequence-level optimum.

Deployed models often sample rather than decode greedily. Under speculative sampling, committed tokens become random, but the same structure yields exact expected labels. For a deterministic proposal, speculative sampling accepts a draft token $d$ with probability $p_T(d)$, the target's sampling probability after temperature and top-$p$/top-$k$ truncation \citep{leviathan2023speculative,chen2023accelerating}.

\begin{proposition}
\label{prop:sampling}
Suppose verification is speculative sampling, the root $r$ is sampled from the target, and each action's proposal is a deterministic function of the committed prefix, as in Proposition~\ref{prop:labels}. Then every routing policy samples its output from the target model, and if action $a$ proposes $d_{1:K}$ after $r$, its expected payoff is
\begin{equation}
\mathbb E\bigl[L_a\mid x_{1:n},r\bigr]
=1+\sum_{k=1}^{K}\prod_{i=1}^{k}p_T\bigl(d_i\mid x_{1:n},r,d_{<i}\bigr).
\label{eq:sampled}
\end{equation}
For a draft tree with distinct siblings, the sum runs over the tree's nodes and each product over the path to the node.
\end{proposition}

One teacher-forced target pass over a proposal therefore yields its label. The proof is in Appendix~\ref{app:sampling}, where Monte Carlo estimates agree with Equation~\ref{eq:sampled} to within 0.9\%.

Given predicted committed tokens $\widehat L_a$ and costs $\widehat C_a$, \method{} chooses
\begin{equation}
a_t=\arg\min_{a\in\mathcal A}\frac{\widehat C_a(s_t)}{\max\bigl(1,\widehat L_a(x_{1:n_t})\bigr)}.
\label{eq:router}
\end{equation}
The rule compares actions with different proposal structures in a common unit, time per committed token, and requires no comparability between their drafts. It is also invariant to a common rescaling of costs: for any $k>0$,
\begin{equation}
\arg\min_a\frac{k\,\widehat C_a(s)}{\widehat L_a(x_{1:n})}
=\arg\min_a\frac{\widehat C_a(s)}{\widehat L_a(x_{1:n})}.
\label{eq:scale}
\end{equation}
A faster GPU that accelerates every action by the same factor therefore leaves every decision unchanged. Only changes in relative cost alter decisions---batching, for instance, makes tree verification more expensive relative to target-only decoding---and these enter through $\widehat C_a$ without changing the payoff predictor. Figure~\ref{fig:decision} in Appendix~\ref{app:implementation} illustrates this geometry.

\section{SpecRouter}
\label{sec:method}
\method{} has two components: a payoff predictor shared by all actions and a cost model for the current deployment. The predictor $f_\theta(h_n,z_n)$ outputs one committed-token estimate per action. For Llama, it reads the inputs to target layers 16 and 29, each projected to 32 dimensions. It also reads eight prefix statistics $z_n$, such as n-gram match length and generation position, and a two-hidden-layer MLP maps all inputs to the outputs (583,237 parameters; Appendix~\ref{app:implementation}). The inputs are by-products of target execution and prefix bookkeeping, so scoring the pool requires no additional forward pass, and no candidate proposal or future verification result is an input. A $1+\operatorname{softplus}$ output link enforces $\widehat L_a\geq1$, and the target-only output is fixed to one.

Offline collection evaluates every action at shared prefixes of the training requests and records the vector of committed tokens alongside causal features. The loss combines regression on committed tokens with a term that weights errors by the decisions they induce. With costs $C_a$, predicted ratios $\widehat q_a=C_a/\max(1,\widehat L_a)$, their mean $\bar q$, and soft selections $\pi_a=\operatorname{softmax}_a(-\widehat q_a/(\tau\bar q))$, the loss for a labeled prefix is
\begin{equation}
\mathcal L(\theta)=\frac{\lambda_{\rm reg}}{|\mathcal A|}
\sum_a\operatorname{Huber}_\delta(\widehat L_a,L_a)
+\sum_a\pi_a\frac{C_a}{\max(1,L_a)}.
\label{eq:training}
\end{equation}
The second term is the realized cost per token of the soft decision, following the predict-then-optimize view that predictions should be judged by the decisions they produce \citep{elmachtoub2022spo}; the first keeps outputs interpretable as token counts. Because a policy that commits $k$ tokens decides again $k$ positions later, it reaches only a policy-dependent subset of the labeled prefixes; two causal refitting rounds reweight training toward the decision points the current policy reaches, as in dataset aggregation \citep{ross2011dagger}.

An action's cost comprises proposal, verification, cache catch-up, and routing overhead. Unselected neural drafters keep their weights resident and catch up on the committed prefix when next selected, and this catch-up is charged to their cost. A routing charge common to all actions stays in each numerator; divided by different lengths, it does not cancel. In the primary executor, costs are linear in context length and cache catch-up, with shared slopes and per-workload intercepts fitted on training requests. The batched transfer executor fits each action's cost by non-negative least squares on context length, cache catch-up, and proposal length, with no workload identity.

In synchronous batches, requests keep separate tokens, caches, and verification state, while neural calls run as true tensor batches. One action is chosen per batch block by minimizing
\begin{equation}
\frac{\widehat C_a(s_{\mathcal B})}{\sum_{i\in\mathcal B}\widehat L_a\bigl(x^{(i)}_{1:n_i}\bigr)}
\label{eq:batch}
\end{equation}
over the active requests $\mathcal B$, with the predictor evaluated per request and unchanged. Because the batch's cost is divided by the payoff summed over its requests, copying is chosen only when the requests inside copyable spans justify verifying the whole batch.

Any proposal mechanism can join the pool if its payoff at a stored prefix can be computed offline; Propositions~\ref{prop:labels} and~\ref{prop:sampling} guarantee this when (i)~the proposal is a deterministic function of the committed prefix and fixed state, such as weights or a frozen datastore, and (ii)~the action can catch up to a prefix it did not produce, with the catch-up charged to its cost. Adding an action, or another configuration of an existing one, then requires its labels, one output head, and a cost; the existing heads are unaffected. Section~\ref{sec:results} adds a parallel drafter, a native multi-token prediction head, domain-specialized experts, and several EAGLE-3 trees in this way (Appendix~\ref{app:generality}). Labeling the four smaller EAGLE-3 configurations of Section~\ref{sec:transfer} on 2,500 requests took 7.4 GPU-hours, and training their heads took 11 seconds.

\begin{table}[t]
\centering
\caption{\textbf{\method{} is the fastest deployable selector on both targets and exceeds the per-workload best fixed action chosen in hindsight.} Primary campaign: macro decode speedup over target-only on 16 workloads, with 95\% confidence intervals. Italic rows use test-time hindsight and are not deployable (Section~\ref{sec:setup}). Bottom: a separate campaign in which every action's configuration (draft lengths, SAM cap, and EAGLE-3 tree) is tuned on validation requests (Appendix~\ref{app:tuned}).}
\label{tab:main}
\small
\setlength{\tabcolsep}{8pt}
\begin{tabular}{@{}lcc@{}}
\toprule
Method & Llama-3.1-8B & Qwen3-8B \\
\midrule
EAGLE-3 (best single action) & 2.12 [2.10, 2.14] & 2.33 [2.31, 2.35] \\
SuffixDecoding-style threshold & 2.52 [2.50, 2.55] & 2.74 [2.73, 2.74] \\
HVD-style threshold & 2.55 [2.47, 2.66]$^\ast$ & 2.85 [2.77, 2.95]$^\ast$\\
\method{} & \textbf{2.75} [2.73, 2.78] & \textbf{2.95} [2.92, 2.98] \\
\midrule
\textit{Workload-best fixed (hindsight)} & \textit{2.53} & \textit{2.71} \\
\textit{Local hindsight reference} & \textit{3.08} & \textit{3.31} \\
\midrule
EAGLE-3, tuned tree & 2.22 & 2.53 \\
\method{}, tuned pool & \textbf{2.83} & \textbf{3.14} \\
\bottomrule
\end{tabular}
\par\smallskip
\parbox{\linewidth}{\footnotesize$^\ast$Later native measurement of the same policy on 1,600 requests, with one checkpoint and one timing run per request; 95\% paired request-bootstrap interval.}
\end{table}

\section{Experimental Setup}
\label{sec:setup}

\textbf{Targets and workloads.} We evaluate Llama-3.1-8B-Instruct and Qwen3-8B \citep{grattafiori2024llama,yang2025qwen3} on the sixteen workloads and prompt sources of HVD \citep{su2026hvd}, which span document editing, code, tool use, SQL, multi-hop QA, long-document summarization, and chat. Each target is evaluated on 100 test requests per workload (HVD reports 20), 1,600 in total, disjoint from the requests used for fitting and validation. Decoding is greedy with a 256-token output limit, with Qwen3's thinking mode disabled; Section~\ref{sec:generality} evaluates sampling, thinking mode, and larger targets. The Llama predictor is trained on 10,000 source-balanced requests. Appendix~\ref{app:protocol} gives the hardware, precision, checkpoints, and predictor layers for both targets.

\textbf{Action pool.} The pool contains request-local n-gram lookup (N-gram, up to eight tokens) and a request-local suffix copier in the style of SAM (SAM, up to 64 tokens). It also contains a small standalone draft model proposing eight tokens (Draft LM), EAGLE-3 with a $32/8/4$ tree, and target-only decoding. Fixed policies and routers share action implementations. Table~\ref{tab:main} also reports a pool with every action's configuration tuned on validation requests (Appendix~\ref{app:tuned}).

\textbf{Baselines.} EAGLE-3 is the fastest single action on average for both targets. The SuffixDecoding-style threshold uses SAM when its match score exceeds a validation-tuned threshold and EAGLE-3 otherwise \citep{oliaro2025suffixdecoding}. The HVD-style threshold follows HVD's decision structure---a threshold on a learned copy payoff with an EAGLE fallback \citep{su2026hvd}---using \method{}'s SAM head.\footnote{HVD's implementation was not public when our experiments were run, and its reported results use a different runtime on H100 GPUs, so we compare decision structures within one executor.} UCB and EXP3 follow BanditSpec's published equations, with committed length as reward and statistics reset per request \citep{hou2025banditspec}. HedgeSpec \citep{liu2026notabandit} is compared on its own released expert pool, running its public code.

\textbf{Measurement campaigns.} Each campaign is internally matched, and we compare numbers only within a campaign. (i)~The primary campaign (Tables~\ref{tab:main}, \ref{tab:fullgrid}, and~\ref{tab:drivers}) measures decode-only speedup at batch size one with a 256-token cap. For workload $w$ and policy $p$, $S_{w,p}=T_{w,\mathrm{AR}}/T_{w,p}$, where $T$ sums decode time over the workload's requests, including routing, proposal, verification, and state maintenance and excluding prefill. We report the unweighted mean over workloads (macro); Appendix~\ref{app:grid} gives geometric means and medians. Three training seeds each receive three timing repetitions, and 95\% confidence intervals reflect both sources of variation. (ii)~A separately remeasured online-selection campaign (Table~\ref{tab:online}, first row) runs UCB, EXP3, EAGLE-3, and \method{} together in the same five-action Llama executor. (iii)~The expert-pool campaign (Table~\ref{tab:online}, second row) uses HedgeSpec's released EAGLE experts, its seven-domain data, and a 512-token cap. (iv)~The deployment campaign (Figure~\ref{fig:transfer}) runs a fixed Llama checkpoint in a synchronous batched executor on A40 and H200 GPUs at batch sizes 1, 4, and 16. It measures pooled request-inclusive speedup, including prefill and setup, on the same 1,600 requests with three timing repetitions. Further matched campaigns are described in Appendix~\ref{app:protocol}.

\textbf{Hindsight references.} Two references use test-time information and are not deployable. \emph{Workload-best fixed} picks, for each workload, the fastest single action after measuring all of them. The \emph{local hindsight reference} picks, at each block it reaches, the action with the lowest realized cost per committed token; it knows realized payoffs but not future costs, so it measures remaining local headroom rather than a sequence-level upper bound.

\section{Results}
\label{sec:results}
\subsection{SpecRouter is the fastest deployable selector}
\label{sec:mainresults}
\method{} is the fastest deployable selector on both targets (Table~\ref{tab:main}). It reaches $2.75\times$ on Llama-3.1-8B and $2.95\times$ on Qwen3-8B. Fixed EAGLE-3, the strongest single action, reaches $2.12\times$ and $2.33\times$; \method{}'s macro speedup is 30\% higher on Llama and 27\% higher on Qwen. The strongest hybrid, the HVD-style threshold, reaches $2.55\times$ and $2.85\times$. The SuffixDecoding-style threshold alone roughly matches the hindsight workload-best action on Llama ($2.52\times$ versus $2.53\times$), so the threshold hybrids are strong baselines. \method{} beats it on 15 of 16 Llama and 13 of 16 Qwen workloads. The advantage over the hindsight workload-best action also holds for the geometric mean, for the median, and without FineEdit (Appendix~\ref{app:grid}). Tuning each action's configuration on validation requests leaves the margin nearly unchanged: over the tuned pool, \method{} reaches $2.83\times$ and $3.14\times$, 27.5\% and 24.2\% above tuned EAGLE-3. On Llama, \method{} uses 15.6\,ms per committed token versus 24.6\,ms for EAGLE-3, a 37\% reduction, while committing 3.73 versus 2.78 tokens per block (Appendix~\ref{app:acceptance}). Commitment length alone does not determine efficiency: the Draft LM commits 5.03 tokens per block but uses 24.8\,ms per committed token. Scoring the pool costs 0.37\,ms per block (0.66\% of decode time), and all timings include it.

\begin{table}[t]
\centering
\caption{\textbf{No fixed action is best everywhere; \method{} exceeds the best fixed action on 15 of 16 Llama and 13 of 16 Qwen workloads.} Primary campaign: decode speedup over target-only for each workload; the fastest fixed action is underlined. The local hindsight reference is not deployable (Section~\ref{sec:setup}).}
\label{tab:fullgrid}
\scriptsize
\setlength{\tabcolsep}{3.1pt}
\begin{tabular}{@{}lrrrrrrcrrrrrr@{}}
\toprule
& \multicolumn{6}{c}{\textbf{Llama-3.1-8B}} & & \multicolumn{6}{c}{\textbf{Qwen3-8B}} \\
\cmidrule(lr){2-7}\cmidrule(l){9-14}
Workload & N-gram & SAM & \shortstack{Draft\\LM} & EAGLE-3 & \method{} & \shortstack{Local\\hindsight} & & N-gram & SAM & \shortstack{Draft\\LM} & EAGLE-3 & \method{} & \shortstack{Local\\hindsight} \\
\midrule
Delegate-52 & 1.52 & \underline{1.88} & 1.71 & 1.23 & \textbf{2.68} & 3.17 & & 0.95 & 1.40 & 1.26 & \underline{2.44} & \textbf{2.61} & 2.94 \\
FineEdit & 2.93 & \underline{4.74} & 2.10 & 1.42 & \textbf{5.85} & 6.49 & & 3.14 & \underline{8.05} & 0.82 & 2.45 & \textbf{10.11} & 11.18 \\
\addlinespace[2pt]
RepoBench & 1.43 & \underline{1.87} & 1.64 & 1.00 & \textbf{2.15} & 2.53 & & 1.04 & \underline{1.57} & 1.31 & 1.47 & \textbf{1.94} & 2.46 \\
SWE-Bench & 1.21 & 1.32 & 1.32 & \underline{1.87} & \textbf{2.13} & 2.50 & & 1.05 & 1.23 & 1.02 & \underline{2.12} & \textbf{2.23} & 2.51 \\
Magicoder & 1.29 & 1.29 & 1.95 & \underline{3.14} & \textbf{3.27} & 3.62 & & 1.15 & 1.22 & 1.44 & \underline{2.58} & \textbf{2.64} & 2.98 \\
MBPP & 1.30 & 1.30 & 2.22 & \underline{3.52} & \textbf{3.59} & 3.88 & & 1.36 & 1.36 & 1.79 & \underline{2.80} & \textbf{3.00} & 3.35 \\
\addlinespace[2pt]
BFCL & 0.90 & 1.32 & \underline{1.38} & 1.06 & \textbf{1.63} & 1.90 & & 0.74 & 1.29 & 1.43 & \underline{1.96} & \textbf{2.25} & 2.62 \\
Spider & 1.09 & 1.13 & 1.90 & \underline{2.04} & \textbf{2.10} & 2.54 & & 1.08 & 1.13 & \underline{1.71} & 1.37 & \textbf{1.87} & 2.21 \\
\addlinespace[2pt]
HotpotQA & 1.65 & 1.79 & 1.23 & \underline{3.25} & \textbf{3.35} & 3.60 & & 1.48 & 1.72 & 1.08 & \underline{2.89} & \textbf{3.00} & 3.40 \\
MuSiQue & 1.38 & \underline{1.67} & 1.29 & 1.40 & \textbf{1.93} & 2.32 & & 1.07 & 1.58 & 1.00 & \underline{2.70} & \textbf{2.75} & 3.06 \\
2WikiMHQA & 1.59 & 1.61 & 1.37 & \underline{3.05} & \textbf{3.16} & 3.35 & & 1.61 & 1.65 & 1.39 & \underline{2.81} & \textbf{2.92} & 3.31 \\
\addlinespace[2pt]
InfiniteBench & 0.72 & \underline{1.16} & 0.96 & 0.89 & \textbf{1.19} & 1.46 & & 0.64 & 1.18 & 0.89 & \underline{2.00} & \textbf{2.21} & 2.42 \\
CNN/DM & 1.23 & 1.38 & 1.20 & \underline{2.51} & \textbf{2.54} & 2.82 & & 1.12 & 1.28 & 0.80 & \underline{2.13} & \textbf{2.13} & 2.41 \\
GovReport & 1.13 & \underline{1.66} & 1.49 & 0.84 & \textbf{1.73} & 1.98 & & 0.69 & 1.37 & 0.72 & \underline{2.64} & \textbf{2.62} & 2.83 \\
\addlinespace[2pt]
Alpaca & 1.12 & 1.12 & 1.65 & \underline{3.40} & \textbf{3.36} & 3.49 & & 1.10 & 1.11 & 1.07 & \underline{2.63} & \textbf{2.61} & 2.77 \\
MT-Bench & 1.22 & 1.26 & 1.75 & \underline{3.26} & \textbf{3.34} & 3.63 & & 1.11 & 1.14 & 1.00 & \underline{2.34} & \textbf{2.38} & 2.55 \\
\midrule
\textit{Mean} & 1.36 & 1.66 & 1.57 & \underline{2.12} & \textbf{2.75} & 3.08 & & 1.21 & 1.77 & 1.17 & \underline{2.33} & \textbf{2.95} & 3.31 \\
\bottomrule
\end{tabular}
\end{table}

\method{} exceeds the best fixed action chosen in hindsight, most where actions are complementary (Table~\ref{tab:fullgrid}). The fastest fixed action changes across workloads: on Llama it is SAM on six workloads, the Draft LM on one, and EAGLE-3 on nine. \method{} beats this per-workload choice on 15 of 16 Llama and 13 of 16 Qwen workloads. The gains are concentrated: 14--43\% on six Llama workloads (Delegate-52, FineEdit, RepoBench, SWE-Bench, BFCL, MuSiQue), where several actions are competitive. On the other ten, one action dominates, and \method{} matches it with a gain below 5\%. Routing also avoids EAGLE-3's long-context degradation \citep{lee2025owl}: on RepoBench, InfiniteBench, and GovReport, fixed EAGLE-3 reaches $1.00\times$, $0.89\times$, and $0.84\times$ on Llama. \method{} reaches $2.15\times$, $1.19\times$, and $1.73\times$ on the same workloads.

\begin{table}[t]
\centering
\caption{\textbf{\method{} outperforms online selectors, including HedgeSpec on its own expert pool.} Macro decode speedup on Llama-3.1-8B (request-inclusive for the expert-pool row); each row is a separately matched campaign (Section~\ref{sec:setup}). Expert-pool row: native end-to-end runs at a 512-token cap; HedgeSpec and \method{} both use $60/7/10$ trees for every expert, and each is normalized to its own runtime's autoregressive baseline (Appendix~\ref{app:online}). HedgeSpec's domain-matched expert, which needs domain labels, reaches $4.26\times$. ---: not run end to end on this pool. $^\dagger$Not defined for this pool (App.~\ref{app:online}).}
\label{tab:online}
\small
\setlength{\tabcolsep}{4pt}
\begin{tabular}{@{}lrrrrrr@{}}
\toprule
Action pool & EAGLE-3 & UCB & EXP3 & HedgeSpec & \method{} & \textit{Local hindsight} \\
\midrule
Five actions (16 workloads) & 2.16 & 1.80 & 1.73 & n/a$^\dagger$ & \textbf{2.77} & \textit{3.09} \\
HedgeSpec's experts (7 domains) & --- & --- & --- & 3.79 & \textbf{4.16} & --- \\
\bottomrule
\end{tabular}
\end{table}

\method{} also outperforms online selectors, including HedgeSpec on its own expert pool (Table~\ref{tab:online}). In the remeasured pool, UCB and EXP3 reach $1.80\times$ and $1.73\times$, below fixed EAGLE-3 ($2.16\times$). With statistics reset at every request, they spread their blocks almost evenly over the actions: EAGLE-3 receives only 21\% of them, and the Draft LM, which commits the most tokens per block but is the most expensive action, receives the most (Appendix~\ref{app:online}). BanditSpec's throughput reward, which accounts for cost, does not close the gap: the best of eight variants reaches $1.84\times$ on Llama and $1.67\times$ on Qwen under sampling, below fixed EAGLE-3 ($2.03\times$ and $2.20\times$; Appendix~\ref{app:online}). On HedgeSpec's released experts and data, executed end to end with the same $60/7/10$ tree for every expert, \method{} reaches $4.16\times$ versus $3.79\times$ for HedgeSpec at HedgeSpec's 512-token cap and leads in all seven domains. It comes within 2.2\% of the domain-matched expert ($4.26\times$), although its payoff predictor uses no domain labels.

\subsection{The gains hold across decoding settings and model scale}
\label{sec:generality}
\begin{wraptable}{r}{0.52\linewidth}
\centering
\caption{\textbf{Margin over EAGLE-3 under sampling and at larger scale.} Macro decode speedup, batch size one (Appendices~\ref{app:sampling},~\ref{app:generality}).}
\label{tab:generality}
\small
\setlength{\tabcolsep}{3pt}
\begin{tabular}{@{}lrrr@{}}
\toprule
Target, setting & EAGLE-3 & \method{} & Gain \\
\midrule
Llama-3.1-8B, $T=0.6$ & 2.03 & \textbf{2.56} & +26\% \\
Qwen3-8B, $T=0.7$ & 2.20 & \textbf{2.82} & +28\% \\
Qwen3-32B, greedy & 2.13 & \textbf{2.66} & +25\% \\
Llama-3.3-70B, greedy & 2.64 & \textbf{3.61} & +37\% \\
\bottomrule
\end{tabular}
\end{wraptable}
The primary campaign uses greedy decoding, non-thinking prompts, and 8B targets. Each could change which drafter is best. Table~\ref{tab:generality} relaxes these choices. Under sampling, neural drafting loses acceptance as quickly as copying, so the greedy-trained predictor, used unchanged, stays 26--28\% faster than EAGLE-3 at each model's recommended settings, and a predictor trained only on the sampled labels of Proposition~\ref{prop:sampling} is 22--25\% faster in all four sampled settings (Appendix~\ref{app:sampling}). With Qwen3's thinking mode, which generates a reasoning trace before the answer, EAGLE-3 is the fastest single drafter, whereas SAM is fastest with thinking disabled; \method{} follows the shift and exceeds the best single drafter by 14\% and 40\%, respectively. With a predictor trained for each larger target by the same recipe, the margin over EAGLE-3 is 24.9\% on Qwen3-32B and 36.7\% on Llama-3.3-70B.

The margin is unchanged under CUDA Graphs, grows with output length (from 29\% at 256 tokens to 58\% at 2,048 on Llama), and extends to other drafter families: with each added to the pool, \method{} is 25.9\% faster than the parallel drafter PARD \citep{an2025pard} alone and 15\% faster than the native multi-token prediction head of Qwen3.5-9B \citep{qwen35} alone in SGLang \citep{zheng2024sglang} (Appendices~\ref{app:sampling} and~\ref{app:generality}).

\begin{table}[t]
\centering
\caption{\textbf{Comparing costs matters most, and routing must repeat within a request; target states and both loss terms help, while a constant cost per action suffices.} Primary campaign, Llama-3.1-8B: macro decode speedup and its change relative to \method{}. Extension rows test generalization rather than ablation (per-workload values in App.~\ref{app:extension}).}
\label{tab:drivers}
\small
\setlength{\tabcolsep}{5pt}
\begin{tabular}{@{}llrr@{}}
\toprule
Component & Change from \method{} & Speedup & Change \\
\midrule
--- & \method{} (5 actions, target states + statistics, cost rule) & \textbf{2.75} & --- \\
\midrule
Decision rule & Longest predicted commitment (ignores cost) & 2.31 & $-16.0\%$ \\
 & HVD-style threshold on the SAM head & 2.55$^\ast$ & $-7.3\%$ \\
Granularity & Route once per request & 2.46 & $-10.5\%$ \\
Predictor inputs & Prefix statistics only & 2.59 & $-5.8\%$ \\
 & Target states only & 2.69 & $-2.2\%$ \\
Cost model & Static per-action costs & 2.75 & $-0.1\%$ \\
 & No workload intercepts & 2.74 & $-0.4\%$ \\
Training & Regression loss only & 2.68 & $-2.5\%$ \\
 & Decision loss only & 2.63 & $-4.4\%$ \\
 & No causal refitting & 2.66 & $-3.3\%$ \\
\midrule
Extension & Workload held out of training (workload-agnostic costs) & 2.59 & $-5.8\%$ \\
 & + EAGLE-3 $60/7/10$ tree as a sixth action & 2.81 & $+2.2\%$ \\
\bottomrule
\end{tabular}
\par\smallskip
\parbox{\linewidth}{\footnotesize$^\ast$Later native measurement of the same policy on 1,600 requests, with one checkpoint and one timing run per request; 95\% paired request-bootstrap interval.}
\end{table}

\subsection{Cost comparison drives the gain}
\label{sec:drivers}
Comparing costs is the largest single factor in \method{}'s gain (Table~\ref{tab:drivers}). Choosing the action with the longest predicted commitment, ignoring cost, drops speedup by 16\%, from $2.75\times$ to $2.31\times$; no other change costs as much. Deciding with a threshold on the predicted SAM commitment, as the HVD-style baseline does, instead of comparing costs, loses 7.3\%. Routing must also repeat within a request: keeping the first decision for the whole request gives $2.46\times$ ($2.66\times$ on Qwen), below the hindsight workload-best fixed action.

SAM and EAGLE-3 commit 84\% of \method{}'s tokens (Appendix~\ref{app:extension}), so the block-level choice between copying and neural drafting carries most of the gain. Learning this choice still outperforms tuning a rule for it: on a pool restricted to target-only, SAM, and EAGLE-3, a retrained \method{} beats every validation-tuned threshold and all eight bandit variants under sampling (Appendix~\ref{app:drivers}).

Target states sharpen routing and bring more actions into use (Figure~\ref{fig:representation} in Appendix~\ref{app:extension}). With prefix statistics alone, the router learns copy-versus-EAGLE arbitration ($2.59\times$) but never selects N-gram or the Draft LM. With target states added, those actions commit 16\% of tokens and speedup reaches $2.75\times$ (Figure~\ref{fig:representation}b). The advantage holds at every training budget, while the statistics-only predictor levels off after 2,500 requests (Figure~\ref{fig:representation}a). Prefix statistics resemble HVD's cache and position features, so the statistics-only row also approximates HVD's inputs under our cost rule. Across five settings from 8B to 70B, target states add 4.6--6.2\% in four and match the statistics-only predictor in the fifth. Exact supervision and cost comparison carry most of the value: every lighter router trained on the same labels with the same cost rule beats EAGLE-3 (Appendix~\ref{app:drivers}).

The cost model can be simple, and both loss terms help. A constant cost per action matches the fitted model ($2.75\times$), and removing workload intercepts gives $2.74\times$, so neither workload identity nor state-dependent costs are needed in this executor. Regression alone and the decision term alone lose 2.5\% and 4.4\%. Without causal refitting, speedup falls 3.3\%, and one refitting round already recovers most of it ($2.73\times$; Appendix~\ref{app:extension}).

The predictor also extends beyond its training workloads and action pool. Trained with each workload held out in turn and with workload-agnostic costs, \method{} reaches $2.59\times$, still above the hindsight workload-best fixed action ($2.53\times$) and both thresholds, which were tuned on validation data that includes those workloads. Adding EAGLE-3's larger $60/7/10$ tree as another action raises speedup to $2.81\times$; the tree alone reaches $2.16\times$.

\begin{figure}[t]
\centering
\includegraphics[width=.85\linewidth]{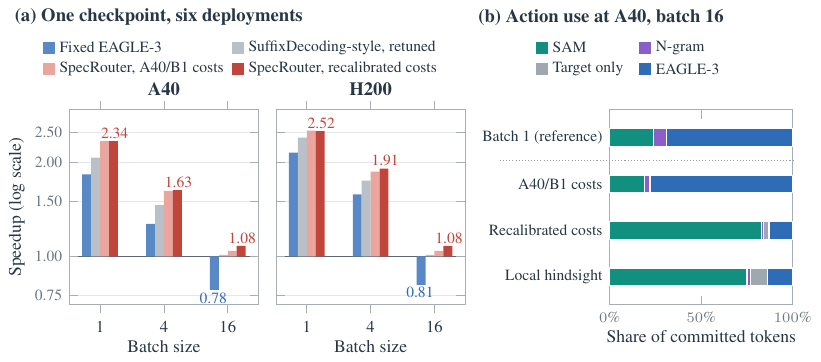}
\caption{\textbf{One payoff predictor, never retrained, is the fastest policy in all six settings of the deployment campaign; at batch size~16, recalibrating costs alone shifts the policy toward SAM.} Deployment campaign: Llama-3.1-8B, pooled request-inclusive speedup over target-only at the same GPU and batch size. (a)~Bars grow from $1\times$, the best fixed policy at batch size~16. (b)~Share of committed tokens at A40, batch size~16. Full grid: App.~\ref{app:fidelity}.}
\label{fig:transfer}
\end{figure}

\subsection{One payoff predictor transfers across deployments}
\label{sec:transfer}
The payoff predictor transfers unchanged, and costs carry over when relative costs are stable (Figure~\ref{fig:transfer}a). With either cost fit, \method{} is faster than the best fixed action and the retuned SuffixDecoding-style threshold in every setting. Costs fitted once on the A40 at batch size one also serve batch size four and the H200: recalibrating them changes speedup by at most 2.1\%. Equation~\ref{eq:scale} predicts this. At these batch sizes, the ratio of the fitted EAGLE-3 and target-only cost intercepts stays between 1.50 and 1.76 on both GPUs, so decisions barely change.

When relative costs change, recalibrating costs alone changes the policy (Figure~\ref{fig:transfer}b). At batch size 16, verification is no longer nearly free: the cost ratio rises to 2.30 on the A40 and 2.25 on the H200, and fixed EAGLE-3 becomes slower than target-only decoding. With the A40/B1 costs, \method{} still speeds up decoding ($1.04\times$) but, on the A40, keeps committing 78\% of tokens through EAGLE-3. With recalibrated costs, the same payoff predictions shift 83\% of tokens to SAM, close to the local hindsight reference's 75\%. They reach $1.08\times$ on both GPUs, versus $1.01\times$ for the retuned SuffixDecoding-style threshold.

A server, however, runs the largest batch that keeps the time per output token (TPOT) within a latency target. For Llama-3.1-8B on an A40, we measure the highest throughput each policy sustains under p90 TPOT limits of 25, 50, and 100\,ms, separately for short ($<$2,048 tokens) and long contexts (Appendix~\ref{app:slo}). Among eight fixed policies---target-only, N-gram, SAM, and five EAGLE-3 configurations---the fastest changes with traffic, limit, and batch size. Table~\ref{tab:slo} and Figure~\ref{fig:pareto} show the results with three timing runs per point. Every fixed policy fails at least one limit at every measured batch size; a single \method{} deployment meets all five, leads the fastest fixed policy in three settings, and is within 3.5\% in the other two, with overlapping 95\% intervals in every setting.

\section{Related Work}
Draft models, Medusa, EAGLE, parallel drafters, and multi-token prediction heads learn to propose \citep{leviathan2023speculative,cai2024medusa,li2024eagle,li2024eagle2,li2025eagle3,an2025pard,gloeckle2024mtp}, while reference-based decoding, REST, SAM, and lookahead decoding reuse or construct continuations without a separate model \citep{yang2023reference,he2024rest,hu2024sam,fu2024lookahead}. Token trees \citep{miao2024specinfer,chen2024sequoia} and adaptive draft lengths and trees \citep{mamou2024disco,huang2025specdecpp,zhang2024adaeagle} shape speculation within one mechanism.

\begin{table}[t]
\centering
\caption{\textbf{Adaptive drafter selection methods.} ``Requires'' lists what each method needs in a new deployment.}
\label{tab:related}
\footnotesize
\setlength{\tabcolsep}{3pt}
\begin{tabular}{@{}llll@{}}
\toprule
Method & Chooses among & Decision & Requires \\
\midrule
\multicolumn{4}{@{}l}{\textit{Threshold hybrids}} \\
SAM decoding & Copying vs.\ auxiliary drafter & Match-length rule & One fixed pair \\
SuffixDecoding & Copying vs.\ a neural fallback & Match-score threshold & Per-deployment threshold \\
HVD & Suffix cache vs.\ EAGLE-3 & Learned-length threshold & Per-deployment threshold \\
\midrule
\multicolumn{4}{@{}l}{\textit{Online selectors}} \\
BanditSpec & Configurations of one method & Online bandit & Exploration while serving \\
MetaSD & Domain drafters & Online bandit & Exploration while serving \\
HedgeSpec & Domain EAGLE-3 experts & Online hedging & Every drafter's payoff online \\
\midrule
\method{} & Any deterministic pool & Min.\ predicted cost/token & Offline labels; cost profile \\
\bottomrule
\end{tabular}
\end{table}

SuffixDecoding and SAM decoding fall back from copying to a neural drafter when the match is weak \citep{oliaro2025suffixdecoding,hu2024sam}, and cascade drafting chains draft models of different sizes \citep{chen2024cascade}. HVD learns the accepted length of cached proposals and thresholds that estimate to arbitrate cache verification against EAGLE, and also studies multiple GPUs and a serving prototype \citep{su2026hvd}. These threshold hybrids arbitrate one fixed pair of drafters with a deployment-specific threshold (Table~\ref{tab:related}), whereas \method{} predicts every action's committed tokens from target state, routes over any pool, and adapts to a deployment by recalibrating costs.

BanditSpec, MetaSD, and HedgeSpec select drafters online from verification feedback \citep{hou2025banditspec,kim2026metasd,liu2026notabandit}, and HedgeSpec observes that a verified trajectory can supply counterfactual information about unselected drafters. Bandits pay to explore and cannot condition on the current context, and HedgeSpec's full-information updates need every drafter's payoff online. \method{} amortizes related information offline into a predictor conditioned on current target state, so only one action executes at inference. An earlier method also named SpecRouter selects multi-level draft/verifier chains \citep{wu2025specrouter}; ours selects a proposal mechanism for a fixed target.

Model routers such as FrugalGPT and RouteLLM trade response quality against inference cost \citep{chen2024frugalgpt,ong2025routellm}. Speculative routing keeps the target fixed, so quality is never at stake; the decision recurs at every block, and its payoff can be supervised exactly.

\section{Limitations}
\label{sec:limitations}
Our primary study uses greedy decoding, 8B targets, outputs of up to 256 tokens (512 in the expert pool), request-local copying, and synchronous batches that share a single action per block; Section~\ref{sec:generality} extends it to sampling, thinking mode, longer outputs, and 32B and 70B targets. Cross-request suffix caches and continuous batching with per-request actions are natural extensions of the same interface. Exact labels and transfer rely on proposals and verification decisions that are reproducible across backends: a change that alters an action's proposals requires relabeling that action (Appendix~\ref{app:fidelity}). Offline collection evaluates every action at every training prefix: the Llama predictor uses 1,648,541 dense counterfactual rows from 10,000 requests, about 120 A40 GPU-hours. Keeping neural drafters resident adds about 3.3\,GB of weights at inference (Appendix~\ref{app:memory}), and cost recalibration uses 160 training requests per setting. Ablations and deployment analyses use Llama only. The serving results in Section~\ref{sec:transfer} use one trained predictor and three timing runs per point.

\section{Conclusion}
\method{} separates what an action would commit, which depends on the continuation, from what it costs, which depends on the deployment. Deterministic greedy verification makes every action's committed tokens an exact offline label, and speculative sampling makes their expectation one, so one target-state predictor scores every action while only one runs. With explicit cost comparison, the resulting router is faster than tuned threshold hybrids and online selectors on sixteen workloads, under greedy decoding and sampling, from 8B to 70B. One unchanged payoff predictor is also the fastest policy in all six settings of the deployment campaign, with only its costs recalibrated, and meets every latency target that any fixed policy meets in batched serving.

\section*{Reproducibility Statement}
Section~\ref{sec:setup} and Appendices~\ref{app:protocol}, \ref{app:implementation}, and~\ref{app:sampling} specify the workloads, generation configurations, label construction under sampling, action configurations, predictor architecture, training hyperparameters, cost models, timing definitions, and baseline implementations. The measurement campaigns use distinct, explicitly defined aggregation protocols, and every reported speedup includes the work performed by the evaluated selector.

\section*{AI Use Statement}
AI-assisted tools supported software development, literature checking, manuscript review, writing, and polishing. The authors are responsible for the resulting code, evidence, citations, and claims.

\begin{figure}[!ht]
\centering
\includegraphics[width=\linewidth]{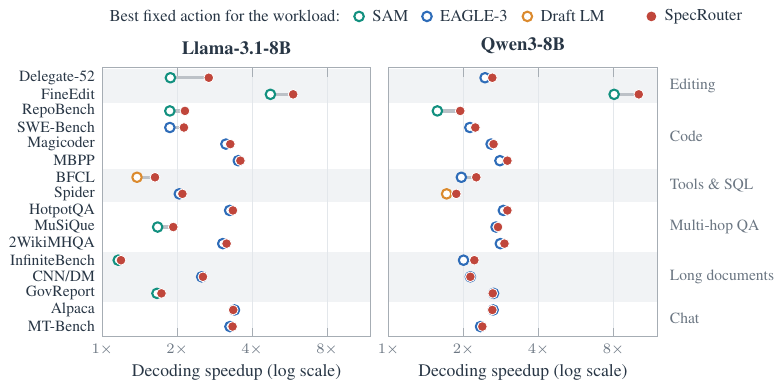}
\caption{\textbf{No fixed action is best everywhere, and \method{} exceeds the best one on most workloads.} Log-scale view of Table~\ref{tab:fullgrid} (primary campaign). Hollow markers: fastest fixed action per workload, colored by action; filled markers: \method{}.}
\label{fig:workloads}
\end{figure}

\begin{figure}[H]
\centering
\includegraphics[width=\linewidth]{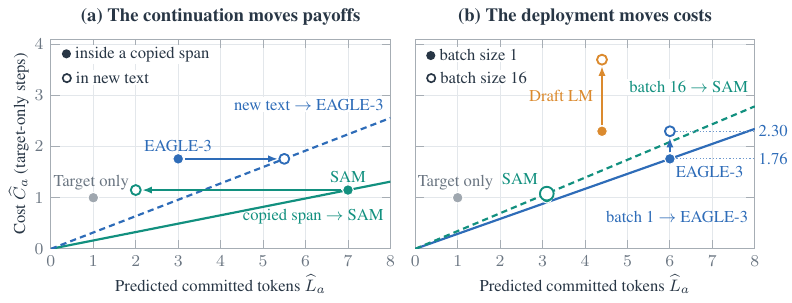}
\caption{\textbf{The cost-per-committed-token rule as geometry: the lowest ray from the origin wins.} Each action is a point at (predicted committed tokens, cost in target-only steps). (a)~The continuation moves points horizontally; (b)~the deployment moves them vertically. EAGLE-3's costs are measured on the A40; other coordinates are illustrative.}
\label{fig:decision}
\end{figure}

\begin{figure}[H]
\centering
\includegraphics[width=\linewidth]{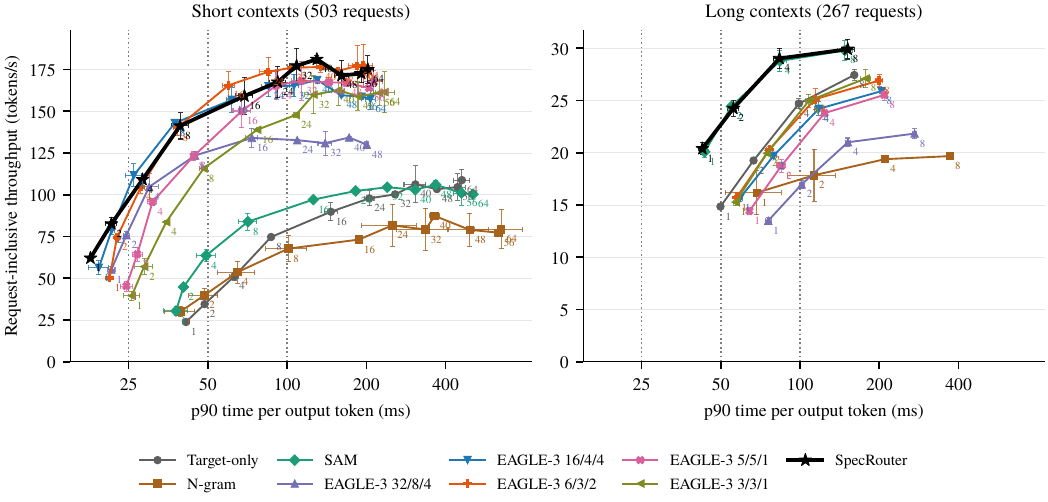}
\caption{{Throughput--latency curves for Llama-3.1-8B on an A40 with synchronous batches and a 128-token output cap. Each point is one batch size (labeled), the mean of three timing runs, with 95\% intervals on both axes; throughput includes prefill. Dotted lines mark the p90 TPOT limits of 25, 50, and 100\,ms. Curves end at the largest measured batch size below each policy's memory limit.}}
\label{fig:pareto}
\end{figure}

\bibliography{references}
\bibliographystyle{iclr2027_conference}
\clearpage
\appendix
\raggedbottom
\noindent\textbf{Appendix roadmap.} Appendix~\ref{app:grid} gives alternative summaries (Table~\ref{tab:robust}) and a log-scale view (Figure~\ref{fig:workloads}) of the per-workload results in Table~\ref{tab:fullgrid}. Appendix~\ref{app:protocol} documents data, implementation, and measurement: workload provenance (Table~\ref{tab:provenance}) and the Llama and Qwen configurations (Tables~\ref{tab:llama-config} and~\ref{tab:qwen-config}), the tuned pool (Table~\ref{tab:tuned}), generation configurations, and the measurement campaigns. Appendix~\ref{app:implementation} illustrates the decision rule (Figure~\ref{fig:decision}) and details the predictor, the threshold and route-once controls, and the cost models of Section~\ref{sec:method}. Appendix~\ref{app:sampling} proves Proposition~\ref{prop:sampling} and reports sampling, thinking-mode, and output-length results (Tables~\ref{tab:sampling} and~\ref{tab:thinking}). Appendix~\ref{app:generality} reports time per committed token (Table~\ref{tab:acceptance}), CUDA Graphs (Table~\ref{tab:cudagraph}), larger targets, and the actions added to the pool (Table~\ref{tab:extensions}). Appendix~\ref{app:extension} supports Table~\ref{tab:drivers} and Figure~\ref{fig:representation}: per-workload controls and the six-action extension (Table~\ref{tab:detail}), predictor inputs and training budget (Tables~\ref{tab:features} and~\ref{tab:scaling}), held-out workloads (Table~\ref{tab:heldout}), prediction diagnostics, selection opportunity by granularity (Table~\ref{tab:selection-levels}), serving-time action masks (Table~\ref{tab:action-masks}), routing traces (Figure~\ref{fig:switching}), and restricted pools, lighter routers, and target states across settings (Tables~\ref{tab:restricted}--\ref{tab:states-settings}). Appendix~\ref{app:online} supports Table~\ref{tab:online}: the matched five-action run (Tables~\ref{tab:matched-selectors} and~\ref{tab:bandit-shares}), throughput-reward bandits, end-to-end expert-pool runs (Table~\ref{tab:hedgespec-live}), and the per-domain end-to-end results (Tables~\ref{tab:expert-native-256} and~\ref{tab:expert-native-512}). Appendix~\ref{app:fidelity} supports Figure~\ref{fig:transfer} with the full transfer grid (Table~\ref{tab:transfer}) and a backend that changes proposals, and gives the serving evaluation under latency targets (Table~\ref{tab:slo} and Figure~\ref{fig:pareto}) and memory and prefill--decode disaggregation results (Table~\ref{tab:kv}).

\section{Complete Primary Workload Grid}
\label{app:grid}
Table~\ref{tab:fullgrid} in Section~\ref{sec:mainresults} reports the primary-campaign fixed-action and routing results for every workload on both targets; Table~\ref{tab:main} and the summaries below are computed from it. Macro denotes an unweighted mean over workloads, not a pooled throughput ratio. The local hindsight reference is defined in Section~\ref{sec:setup}. The fastest fixed action is SAM on six Llama workloads, the Draft LM on one, and EAGLE-3 on nine; on Qwen, EAGLE-3 leads on thirteen workloads, SAM on two, and the Draft LM on one.

\paragraph{Aggregation across workloads.}
Table~\ref{tab:robust} summarizes the workload entries in Table~\ref{tab:fullgrid}. The geometric mean is $\exp(|\mathcal W|^{-1}\sum_w\log S_{w,p})$; medians are taken across workload speedups. These summaries describe the workload grid, computed at recorded precision, rather than uncertainty across training seeds. Workload-best fixed takes the fastest fixed action separately on each workload before aggregation. The router exceeds that comparator on 15 of 16 Llama workloads and 13 of 16 Qwen workloads; Qwen has one tie at displayed precision and two losses. The median workload-level gain over workload-best fixed is 3.81\% on Llama and 4.55\% on Qwen. Over the same grid, the geometric mean of the local hindsight reference is $2.90\times$ on Llama and $3.02\times$ on Qwen, and that of the SuffixDecoding-style threshold on Llama is $2.31\times$.

\begin{table}[H]
\centering
\caption{\textbf{\method{}'s advantage over workload-best fixed holds under every summary, including without FineEdit.} Primary campaign; decode speedup over target-only, computed from Table~\ref{tab:fullgrid}.}
\label{tab:robust}
\small
\setlength{\tabcolsep}{6pt}
\begin{tabular}{@{}llrrr@{}}
\toprule
Target & Summary & EAGLE-3 & Workload-best fixed & \method{} \\
\midrule
Llama & Arithmetic mean & 2.12 & 2.53 & 2.75 \\
& Geometric mean & 1.87 & 2.35 & 2.56 \\
& Median & 1.96 & 2.28 & 2.61 \\
& Mean excluding FineEdit & 2.16 & 2.38 & 2.54 \\
\midrule
Qwen & Arithmetic mean & 2.33 & 2.71 & 2.95 \\
& Geometric mean & 2.28 & 2.50 & 2.68 \\
& Median & 2.45 & 2.51 & 2.61 \\
& Mean excluding FineEdit & 2.33 & 2.35 & 2.48 \\
\bottomrule
\end{tabular}
\end{table}

\section{Data, Implementation, and Measurement}
\label{app:protocol}

The evaluation combines actions with different proposal structures and cache
requirements. This section specifies what is shared, what is measured, and
how repeated test measurements are aggregated.

\subsection{Data provenance and split}

We use the HVD workload suite and prompt sources \citep{su2026hvd}.
Each target uses 100 test requests per workload, for 1,600 requests in total. Requests are fixed by
identifier, not selected by latency, and stop at the first EOS or the
256-token limit. Upstream dataset identifiers and source-specific prompt
construction follow the sources listed below.

\begin{table}[!ht]
\centering
\caption{\textbf{Every workload contributes 100 test requests per target.} Workload provenance and test population (primary campaign). Identifiers
name upstream datasets; the HVD source manifests fix the prompt construction.}
\label{tab:provenance}
\small
\setlength{\tabcolsep}{4pt}
\begin{tabular}{@{}>{\raggedright\arraybackslash}p{.34\linewidth}>{\raggedright\arraybackslash}p{.50\linewidth}r@{}}
\toprule
Workload & Upstream dataset identifier & Requests \\
\midrule
Delegate-52 & \textnormal{microsoft/delegate52} & 100 \\
FineEdit & \textnormal{YimingZeng/FineEdit\_bench} & 100 \\
RepoBench & \textnormal{tianyang/repobench\_python\_v1.1} & 100 \\
SWE-Bench & \textnormal{SWE-bench/SWE-bench\_Verified} & 100 \\
Magicoder & \textnormal{ise-uiuc/Magicoder-Evol-Instruct-110K} & 100 \\
MBPP & \textnormal{google-research-datasets/mbpp} & 100 \\
BFCL & \textnormal{llamastack/bfcl\_v3} & 100 \\
Spider & \textnormal{NBAmine/xlangai-spider-with-context} & 100 \\
HotpotQA, MuSiQue, 2WikiMHQA & HVD multi-hop QA source manifests & 100 each \\
InfiniteBench, CNN/DM, GovReport & HVD long-document source manifests & 100 each \\
Alpaca, MT-Bench & HVD instruction/chat source manifests & 100 each \\
\bottomrule
\end{tabular}
\end{table}

The Llama predictor is fitted on 10,000 source-balanced requests, with 1,648,541
dense counterfactual rows available and 424,446 selected training rows in the
seed-7 configuration. A separate source-stratified validation fold supplies
checkpoint-selection data, with 32,713 selected validation rows. Test requests
are excluded from fitting and checkpoint selection. Training, validation, and test requests are drawn from the same workload distributions but are disjoint.

\subsection{Action implementations and runtime}

\begin{table}[H]
\centering
\caption{\textbf{Llama-3.1-8B runtime and action configuration.} Primary campaign. Fixed policies and the
router use the same action implementations.}
\label{tab:llama-config}
\small
\begin{tabular}{@{}lp{.68\linewidth}@{}}
\toprule
Component & Configuration \\
\midrule
Target & Llama-3.1-8B-Instruct, FP16, greedy, batch one \\
Hardware/software & A40 (48 GB); PyTorch 2.6.0, Transformers 4.53.3,
CUDA 12.4; Python 3.10.20 \\
EAGLE-3 & \textnormal{EAGLE3-LLaMA3.1-Instruct-8B}, FP16; 32-token proposal
budget, depth parameter 8, top-$k$ 4 \\
Draft LM & Llama-3.2-1B, BF16, eight draft tokens \\
N-gram & Request-local unindexed scan; maximum proposal length eight \\
SAM & Native request-local adaptive suffix-match copying; linear
proposal, cap 64, speculation factor 1, offset 0, minimum token
probability 0.1 \\
Prefill & Draft-LM prompt prefill overlaps target prefill when active \\
Predictor inputs & Inputs to target layers 16 and 29 (each 4,096 $\to$ 32) and eight prefix statistics \\
\bottomrule
\end{tabular}
\end{table}

\begin{table}[H]
\centering
\caption{\textbf{Qwen3-8B runtime and action configuration.} Primary campaign, in the same format as Table~\ref{tab:llama-config}. Fixed policies and the router use the same action implementations.}
\label{tab:qwen-config}
\small
\begin{tabular}{@{}lp{.68\linewidth}@{}}
\toprule
Component & Configuration \\
\midrule
Target & Qwen3-8B, BF16, greedy, batch one \\
Hardware/software & A40 (48 GB); PyTorch 2.6.0, Transformers 4.53.3,
CUDA 12.4; Python 3.10.20 \\
EAGLE-3 & \textnormal{AngelSlim/Qwen3-8B\_eagle3}, BF16; 32-token proposal
budget, depth parameter 8, top-$k$ 4 \\
Draft LM & Qwen3-0.6B, BF16, eight draft tokens \\
N-gram & Request-local unindexed scan; maximum proposal length eight \\
SAM & Native request-local adaptive suffix-match copying; linear
proposal, cap 64, speculation factor 1, offset 0, minimum token
probability 0.1 \\
Prefill & Draft-LM prompt prefill overlaps target prefill when active \\
Predictor inputs & Inputs to target layers 18 and 33 (each 4,096 $\to$ 32) and eight prefix statistics; 10,000 source-balanced training requests \\
\bottomrule
\end{tabular}
\end{table}

The SAM action is a suffix-copy implementation, not a reproduction of every
published SAM or SuffixDecoding variant. EAGLE uses the stated shared tree
configuration; the fixed baseline is that implementation rather than the best
workload-specific tree. Appendix~\ref{app:tuned} reports a pool in which every action's configuration is tuned.

\subsection{Tuned action configurations}
\label{app:tuned}
Draft lengths and tree shapes are usually chosen per method and per model, so a single shared configuration could favor some actions over others. For the tuned pool in Table~\ref{tab:main}, each action's configuration is therefore selected on validation requests and frozen before testing: N-gram proposal length, SAM proposal cap, Draft LM draft length, and the EAGLE-3 tree, with candidates that include the official $60/7/10$ tree. Fixed policies and \method{} use the same tuned actions, and \method{} is trained on labels for the tuned pool. Table~\ref{tab:tuned} lists the selected configurations. Shorter drafts help the Draft LM and, on Llama, EAGLE-3. SAM proposes until its suffix match ends, so its cap rarely matters: in the greedy runs of this campaign no SAM proposal reached 64 tokens, and SAM proposes 1.4--1.5 tokens on average as a fixed action and 3.0 (Llama) to 6.2 (Qwen) tokens when the router selects it. For comparison, with the shared configuration the margin measured in the same executor is 29.2\% on Llama and 28.1\% on Qwen (greedy rows of Table~\ref{tab:sampling}); tuning every action changes it only to 27.5\% and 24.2\%.

\begin{table}[H]
\centering
\caption{\textbf{Tuning every action on validation data leaves \method{} 24--28\% ahead of tuned EAGLE-3.} Validation-selected configurations and macro decode speedup on the 16 test workloads (greedy, batch size one). EAGLE-3 trees are given as tokens/depth/top-$k$.}
\label{tab:tuned}
\small
\setlength{\tabcolsep}{4pt}
\begin{tabular}{@{}lrrrrrrr@{}}
\toprule
Target & \shortstack{N-gram\\length} & \shortstack{SAM\\cap} & \shortstack{Draft LM\\length} & \shortstack{EAGLE-3\\tree} & \shortstack{Tuned\\EAGLE-3} & \method{} & Gain \\
\midrule
Llama-3.1-8B & 8 & 64 & 3 & $16/4/4$ & 2.22 & \textbf{2.83} & +27.5\% \\
Qwen3-8B & 8 & 32 & 2 & $48/6/8$ & 2.53 & \textbf{3.14} & +24.2\% \\
\bottomrule
\end{tabular}
\end{table}

\subsection{Generation configurations}
\label{app:genconfig}
Unless stated otherwise, decoding is greedy with a 256-token output limit at batch size one. Qwen3 prompts disable thinking mode. Sampling runs use each model's recommended settings---Llama-3.1-8B with $T=0.6$ and top-$p$ 0.9; Qwen3-8B with $T=0.7$, top-$p$ 0.8, and top-$k$ 20---and $T=1.0$. The thinking-mode comparison runs Qwen3-8B with thinking enabled and disabled, a 2,048-token output limit, and the model card's sampling settings for each mode. The expert-pool comparison uses 256- and 512-token limits, the latter following HedgeSpec's evaluation protocol, and the serving evaluation caps outputs at 128 tokens.

\subsection{Generation and verification}

Each policy runs the complete generation loop with native target
verification. The target verifies the selected proposal and determines the
accepted continuation and next root. Generation stops at EOS or the output
limit. Wall-clock measurements include the proposal, verification, and state
updates performed along each policy's generation.

\subsection{Timing and aggregation}

Each action path and policy receives an eight-token warm-up pass that is excluded from timing. Policies are paired by request in rotating order,
and request boundaries are synchronized. Decode cost sums recorded decision,
proposal, verification, commit, and postprocessing intervals. These host
intervals include enqueue and implicit wait time; component values are not
isolated GPU-kernel latencies. Request-inclusive time also charges
target/draft prefill, setup, and cleanup. Loading, compilation, and warm-up
are excluded.

Primary Llama timing workers each use an individually checked A40. Continuous sampling
rejects attempts with foreign GPU occupancy; all valid measurements in the
retained attempt are kept. No fastest-repetition selection is performed.
Each of the three training seeds is evaluated in three timing repetitions;
reported seed-level values average those repetitions. Confidence intervals
account for both training-seed variation and repeated timing measurements.
Because devices differ, fixed actions are remeasured alongside new selectors rather than combined from different runs.

For fixed policy $a$, $T_{w,a}=\sum_{i\in w}T_{i,a}$. Workload-best fixed
has cost $\min_aT_{w,a}$, including target-only among the available actions.
Seed-level statistics average the three repetitions, and the
three-seed summary averages the resulting seed-level statistics.

\subsection{Measurement campaigns}
Each comparison is a matched campaign: all of its policies run together in one executor, on the same requests, with the same normalization, and numbers are compared only within a campaign. The primary campaign (Tables~\ref{tab:main}, \ref{tab:drivers}, and~\ref{tab:fullgrid}) is defined in Section~\ref{sec:setup}. The tuned-pool, sampling, thinking-mode, CUDA Graph, larger-target, and extended-pool campaigns (Tables~\ref{tab:main} and~\ref{tab:generality}) report macro decode speedup with the same definition. The online-selection campaign (Table~\ref{tab:online}, five-action rows) remeasures fixed actions, bandits, and \method{} together in the five-action Llama executor (Appendix~\ref{app:online}). The expert-pool campaign uses HedgeSpec's released experts and data and reports request-inclusive speedup, with HedgeSpec and \method{} each normalized to its own runtime's autoregressive baseline. The deployment campaign (Figure~\ref{fig:transfer}) holds one Llama checkpoint fixed in a synchronous batched executor on A40 and H200 GPUs at batch sizes 1, 4, and 16, runs every policy along the shared greedy reference continuation, which Proposition~\ref{prop:labels} makes policy-independent, and reports pooled request-inclusive speedup, including prefill and setup, with three timing repetitions. The serving campaign (Table~\ref{tab:slo}) generates natively over a measured batch-size grid and reports throughput under latency limits (Appendix~\ref{app:slo}).

\section{Predictor and Integration Details}
\label{app:implementation}

After the target processes $x_{1:n}$, logits at $n$ determine root
$x_{n+1}$. The router consumes layer inputs at position $n$. The next target
pass processes the root and chosen continuation; after committing $L$
tokens, the next router input is at $n+L$. No representation of an
unprocessed root is assumed. Pending target features for EAGLE are retained
across other actions, and cache catch-up is included in the cost before an action is selected.

The following architecture and training settings describe the Llama predictor.
The eight scalars are N-gram match length and its $\log(1+x)$, a repetition
indicator, generated-prefix length and its $\log(1+x)$, context length and
its $\log(1+x)$, and prompt length. They are standardized on fitting data.
Extra executor fields for recent acceptance are not predictor inputs.
Target-layer inputs at layers 16 and 29 are each projected from 4,096 to
32 dimensions with per-layer fusion and LayerNorm. Two width-512 ReLU
hidden layers feed five outputs, using $1+\operatorname{softplus}$ and
zero dropout. The target-only output is fixed to one. The model has 583,237 parameters.

Training uses AdamW, learning rate $0.003$, weight decay $0.001$, batch
size 8,192, at most 60 epochs per round, patience 20, and two causal
refits. Huber delta is 2, regression weight 16, routing temperature 0.8,
and the routing term averages ratios as in Equation~\ref{eq:training}.
Refitting uses deterministic offsets from the training seed; the seed-7
configuration's last refit uses seed 27. Checkpoint selection minimizes hard causal routing cost at the decision points reached by the current policy, with their execution state.

\paragraph{Threshold and route-once controls.}
The SuffixDecoding-style threshold uses one SAM match-score threshold per target, tuned on validation requests, with EAGLE-3 as the alternative. The HVD-style threshold uses the SAM head of the payoff predictor and chooses SAM when $\widehat L_{\rm SAM}\geq k$, otherwise EAGLE-3. Validation searches $k\in\{2,4,6,8,12,16\}$ and selects $k=2$. The route-once control uses the first block's prediction to choose an action and holds that choice throughout the request.

\paragraph{Cost-model variants.}
The primary cost model uses shared slopes with workload-specific intercepts. Static costs replace its state dependence with a calibrated scalar per action. Workload-agnostic costs remove the workload intercepts. In the deployment campaign, each non-negative least-squares model includes an intercept, context length, neural-cache catch-up, and proposal-token terms, fitted on training requests. The A40/B1 and recalibrated variants differ only in which deployment provides the cost fit. One common action is selected per synchronous batch block, while requests retain separate tokens, masks, accepted paths, and drafter state. In this executor, the eager Draft LM costs approximately three to five times target-only and receives no selected tokens.

\section{Sampling, Thinking Mode, and Output Length}
\label{app:sampling}
The primary campaign decodes greedily, disables Qwen3's thinking mode, and caps outputs at 256 tokens. This appendix proves Proposition~\ref{prop:sampling}, validates the sampled labels, and relaxes each of these choices.

\subsection{Proof of Proposition~\ref{prop:sampling}}
Fix a prefix $x_{1:n}$ and root $r$, and let action $a$ propose a tree $\mathcal T_a$ of tokens after $r$ whose siblings are distinct; a chain $d_{1:K}$ is the tree with one child per node. For a deterministic proposal, speculative sampling at a node $u$ accepts a child $v$ with probability $p_T(v\mid\cdot)$ and otherwise samples a replacement from the target's residual distribution, which for a point-mass draft is $p_T$ restricted to the other tokens. This is equivalent in distribution to sampling $t\sim p_T(\cdot\mid x_{1:n},r,\text{path to }u)$ and descending to the child equal to $t$ if one exists; otherwise $t$ becomes the next root and the block ends, and if verification reaches a leaf, the target's next sample becomes the next root. Every committed token is therefore a sample from $p_T$ given the committed prefix, and by induction over blocks every routing policy samples its output from the target model, whatever action it selects. Because siblings are distinct, at most one child of each node matches, so the accepted nodes form a path from $r$ and
\[
L_a-1=\sum_{v\in\mathcal T_a}\mathbf 1[v\text{ accepted}].
\]
Node $v$ is accepted exactly when the target's sample matches every node on the path from $r$ to $v$, which has probability $\prod_{u\in\mathrm{path}(v)}p_T(u\mid x_{1:n},r,\text{ancestors of }u)$. Taking expectations and using linearity gives the tree form of Equation~\ref{eq:sampled}; for a chain, the nodes are $d_1,\ldots,d_K$ and the path to $d_k$ is $d_{1:k}$, which gives Equation~\ref{eq:sampled}. All probabilities are read from one teacher-forced target pass over the proposal (with a tree attention mask for trees). \hfill$\square$

\subsection{Label validation and results under sampling}
We compare the closed-form labels of Equation~\ref{eq:sampled} with Monte Carlo estimates in four sampling settings, for four drafters (N-gram, SAM, Draft LM, and EAGLE-3), at 200 prefixes with 32 sampled verifications each. The closed-form and Monte Carlo means agree to within 0.9\%.

Table~\ref{tab:sampling} extends the sampling rows of Table~\ref{tab:generality} with $T=1.0$ and with greedy runs from the same campaign, which remeasures every policy and therefore differs slightly from Table~\ref{tab:main}. All rows use the original greedy-trained predictor. Copying loses acceptance as temperature rises: on Llama, SAM commits 1.59 tokens per block at $T=0.6$ and 1.48 at $T=1.0$, while EAGLE-3 falls from 2.75 to 2.46, so the margin changes little. A predictor trained only on sampled labels reaches $2.52\times$ on Llama at $T=0.6$ (+24.1\% over EAGLE-3) and $2.73\times$ on Qwen at $T=0.7$ (+23.9\%), and beats EAGLE-3 by 22--25\% in all four settings. The greedy-trained predictor is slightly faster still, so one greedy labeling pass serves every temperature.

\begin{table}[H]
\centering
\caption{\textbf{\method{}'s margin over EAGLE-3 holds at every temperature.} Sampling campaign: macro decode speedup over target-only on 16 workloads (1,600 requests), batch size one; greedy-trained predictor. Llama $T=0.6$ uses top-$p$ 0.9; Qwen $T=0.7$ uses top-$p$ 0.8 and top-$k$ 20.}
\label{tab:sampling}
\small
\setlength{\tabcolsep}{6pt}
\begin{tabular}{@{}llrrrr@{}}
\toprule
Target & Temperature & SAM & EAGLE-3 & \method{} & Gain over EAGLE-3 \\
\midrule
Llama-3.1-8B & 0 (greedy) & 1.70 & 2.17 & \textbf{2.80} & +29.2\% \\
Llama-3.1-8B & 0.6 (recommended) & 1.63 & 2.03 & \textbf{2.56} & +26.4\% \\
Llama-3.1-8B & 1.0 & 1.49 & 1.80 & \textbf{2.24} & +24.6\% \\
\midrule
Qwen3-8B & 0 (greedy) & 1.82 & 2.30 & \textbf{2.95} & +28.1\% \\
Qwen3-8B & 0.7 (recommended) & 1.80 & 2.20 & \textbf{2.82} & +28.0\% \\
Qwen3-8B & 1.0 & 1.77 & 2.20 & \textbf{2.82} & +27.9\% \\
\bottomrule
\end{tabular}
\end{table}

\subsection{Thinking mode}
In thinking mode, Qwen3 generates a reasoning trace before its answer, which changes what the output tokens contain and therefore which drafter is best. With a 2,048-token limit on all 16 workloads, EAGLE-3 is the fastest single drafter with thinking enabled and SAM with thinking disabled (Table~\ref{tab:thinking}). \method{} exceeds the best single drafter in both modes.

\begin{table}[H]
\centering
\caption{\textbf{Thinking mode changes the best drafter, and \method{} leads in both modes.} Qwen3-8B, 16 workloads, 2,048-token limit, model-card sampling settings for each mode; macro decode speedup.}
\label{tab:thinking}
\small
\setlength{\tabcolsep}{8pt}
\begin{tabular}{@{}llrrr@{}}
\toprule
Mode & Best single drafter & Speedup & \method{} & Gain \\
\midrule
Thinking on & EAGLE-3 & 2.44 & \textbf{2.79} & +14.3\% \\
Thinking off & SAM & 2.34 & \textbf{3.28} & +40.0\% \\
\bottomrule
\end{tabular}
\end{table}

\subsection{Output length}
Longer outputs give copying more opportunities, because a generation increasingly repeats its own content. On Llama-3.1-8B with greedy decoding, raising the output limit from 256 to 2,048 tokens leaves fixed EAGLE-3 nearly unchanged ($2.17\times$ and $2.15\times$), while SAM rises from $1.70\times$ to $2.38\times$. \method{} captures this value: its margin over EAGLE-3 grows from 29\% to 58\%. Payoff and cost models that account explicitly for generation position are a natural refinement.

\section{Runtime, Scale, and Extending the Action Pool}
\label{app:generality}
This appendix examines how \method{}'s gain depends on the efficiency metric, the runtime, the target size, and the composition of the action pool.

\subsection{Committed tokens and time per token}
\label{app:acceptance}
Committed tokens per block, often called acceptance length, is the usual measure of drafting quality, but it ignores what each block costs. Table~\ref{tab:acceptance} reports it alongside time per committed token for Llama-3.1-8B (greedy, A40), pooled over all blocks of the 16 workloads. Acceptance length alone misranks actions: the Draft LM commits the most tokens per block but is no faster per token than EAGLE-3. \method{} optimizes time per committed token directly and spends 37\% less of it than EAGLE-3.

\begin{table}[H]
\centering
\caption{\textbf{\method{} spends 37\% less time per committed token than EAGLE-3.} Llama-3.1-8B, greedy, A40, batch size one; pooled over all blocks (total time divided by total committed tokens).}
\label{tab:acceptance}
\small
\setlength{\tabcolsep}{8pt}
\begin{tabular}{@{}lrr@{}}
\toprule
Policy & Committed tokens per block & ms per committed token \\
\midrule
Draft LM & 5.03 & 24.8 \\
EAGLE-3 & 2.78 & 24.6 \\
SAM & 1.63 & 24.9 \\
\method{} & 3.73 & \textbf{15.6} \\
\bottomrule
\end{tabular}
\end{table}

\subsection{CUDA Graphs}
\label{app:runtime}
Optimized runtimes capture decoding in CUDA Graphs to remove kernel-launch overhead, which lowers the cost of every action and can change their relative costs. In the primary Llama runs, the Draft LM's incremental decode path and the payoff MLP use CUDA Graphs, while target verification runs eagerly. The CUDA Graph runtime also captures target verification: KV capacity is static, one graph is captured per token-count bucket with proposals padded to the bucket, and prefix and tree attention masks are explicit. EAGLE-3 tree expansion has its own graphs. N-gram and SAM run on the CPU, and the router's choice reuses the host synchronization that acceptance already requires, so routing adds no synchronization. The payoff predictor is unchanged, and only costs are re-profiled. Table~\ref{tab:cudagraph} reports each runtime relative to autoregressive decoding in the same runtime; the margin is unchanged.

\begin{table}[H]
\centering
\caption{\textbf{The margin over EAGLE-3 is unchanged under CUDA Graphs.} A40, batch size one, 16 workloads; each row relative to target-only decoding in the same runtime. ``Runtime'' refers to target verification.}
\label{tab:cudagraph}
\small
\setlength{\tabcolsep}{8pt}
\begin{tabular}{@{}llrrr@{}}
\toprule
Target & Runtime & EAGLE-3 & \method{} & Gain \\
\midrule
Llama-3.1-8B & Eager & 2.17 & \textbf{2.80} & +29.2\% \\
Llama-3.1-8B & CUDA Graphs & 2.08 & \textbf{2.69} & +29.0\% \\
Qwen3-8B & Eager & 2.30 & \textbf{2.95} & +28.1\% \\
Qwen3-8B & CUDA Graphs & 2.23 & \textbf{2.87} & +28.3\% \\
\bottomrule
\end{tabular}
\end{table}

\subsection{Larger targets}
Larger targets make each verification pass more expensive relative to drafting, which can change the best drafter. For Qwen3-32B and Llama-3.3-70B \citep{yang2025qwen3,grattafiori2024llama}, a new predictor is trained for each target with the recipe of Section~\ref{sec:method}. Qwen3-32B runs on one H200 on all 16 workloads (1,600 test requests); Llama-3.3-70B runs on two H200s with tensor parallelism on eight of the sixteen workloads (800 test requests). \method{} reaches $2.66\times$ versus $2.13\times$ for EAGLE-3 on Qwen3-32B (+24.9\%) and $3.61\times$ versus $2.64\times$ on Llama-3.3-70B (+36.7\%).

\subsection{Extending the action pool}
Table~\ref{tab:extensions} lists the actions added to \method{} with the procedure of Section~\ref{sec:method}: labels at the stored training prefixes, one new output head with the existing heads frozen, and a profiled cost. Each comparison is within one campaign. Beyond these, Medusa heads, REST with a frozen datastore, suffix caches frozen at deployment, and layer skipping with a fixed skip set satisfy both conditions of Section~\ref{sec:method} \citep{cai2024medusa,he2024rest,zhang2024draftverify}. Drafters whose state depends on their own history, such as lookahead n-gram pools or acceptance-adaptive draft lengths \citep{fu2024lookahead,mamou2024disco}, enter as fixed configurations, and drafters that sample their proposals receive unbiased Monte Carlo labels. Under greedy decoding, labeling needs no verification pass; actions that read target features need one teacher-forced target pass per request.

PARD is a public parallel drafter released for both targets \citep{an2025pard}. Added as a sixth action, it becomes the fastest single drafter on Llama ($2.40\times$), and \method{} reaches $3.02\times$, 25.9\% above PARD alone and 9.3\% above the five-action router in the same campaign. On Qwen, EAGLE-3 remains the fastest single drafter ($2.31\times$), and \method{} rises from $2.93\times$ to $2.99\times$.

Token Recycling \citep{luo2025tokenrecycling} is an alternative training-free copy mechanism that reuses candidate tokens from earlier verification steps. Exact labels require state that depends only on the committed prefix, as SAM's does, so we implement Token Recycling with the same property. Replacing SAM with it lowers \method{} from $2.76\times$ to $2.54\times$ on Llama and from $2.93\times$ to $2.53\times$ on Qwen, and adding it beside SAM gives no gain, so SAM is the stronger copy action in this pool.

Some recent models ship with a native multi-token prediction (MTP) head trained with the target, whose cost structure differs from that of a separate drafter. We integrate \method{} into SGLang's hybrid-state runtime \citep{zheng2024sglang} for Qwen3.5-9B \citep{qwen35}, with a pool of the model's native MTP head, N-gram, SAM, and a standalone draft model. Our fixed-MTP policy reproduces SGLang's native MTP output token for token. End to end, \method{} reaches $2.02\times$ versus $1.75\times$ for native MTP alone: it sends 79\% of tokens through MTP and the rest through copying, which MTP cannot provide.

\begin{table}[H]
\centering
\caption{\textbf{Actions added with one output head each.} Llama-3.1-8B unless noted; macro decode speedup at batch size one, each comparison within one campaign.}
\label{tab:extensions}
\small
\setlength{\tabcolsep}{4pt}
\begin{tabular}{@{}>{\raggedright\arraybackslash}p{.30\linewidth}>{\raggedright\arraybackslash}p{.17\linewidth}>{\raggedright\arraybackslash}p{.47\linewidth}@{}}
\toprule
Action(s) & How added & Result \\
\midrule
EAGLE-3 $60/7/10$ tree & Sixth action & $2.75\times\to2.81\times$; tree alone $2.16\times$ (Table~\ref{tab:detail}) \\
PARD & Sixth action & $2.76\times\to3.02\times$, PARD alone $2.40\times$; Qwen: $2.93\times\to2.99\times$ \\
Token Recycling & Replaces SAM & $2.76\times\to2.54\times$; Qwen: $2.93\times\to2.53\times$; no gain beside SAM \\
Native MTP (Qwen3.5-9B, SGLang) & New pool & $2.02\times$ versus MTP alone $1.75\times$ \\
Seven domain EAGLE-3 experts & New pool & $4.14\times$ versus HedgeSpec $3.68\times$ (end to end, 256 tokens; Table~\ref{tab:hedgespec-live}) \\
EAGLE-3 $16/4/4$, $6/3/2$, $5/5/1$, $3/3/1$ & Added for batched serving & Meets every target any fixed policy meets (Table~\ref{tab:slo}) \\
\bottomrule
\end{tabular}
\end{table}

\section{Representation, Action-Set, and Extension Analyses}
\label{app:extension}
\begin{figure}[H]
\centering
\includegraphics[width=\linewidth]{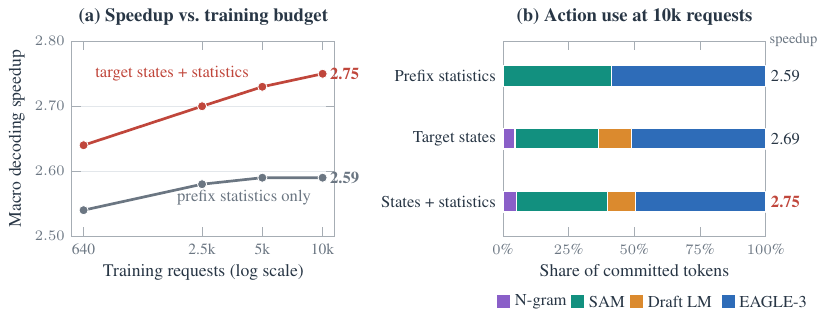}
\caption{\textbf{Target states sharpen routing and bring N-gram and the Draft LM into use.} Primary campaign, Llama-3.1-8B; the states-plus-statistics model is \method{}. (a)~Macro decode speedup versus training requests. (b)~Share of committed tokens by action at 10,000 training requests, with macro speedup at right.}
\label{fig:representation}
\end{figure}

This section gives the per-workload and supplementary evidence behind Table~\ref{tab:drivers} and Figure~\ref{fig:representation}. Table~\ref{tab:detail} gives the workload-level threshold and representation controls and the larger-tree experiment. The $60/7/10$ EAGLE-3 tree uses the same weights, precision, and flags as $32/8/4$. Fixed-tree measurements run on two A40s in opposite order. Its addition as a sixth action supplies one new set of counterfactual labels, one output head, and one calibrated cost; the existing output heads are not retrained. The six-action policy assigns 21\% of committed tokens to the larger tree, concentrated on Alpaca, MT-Bench, MBPP, and Magicoder.

\begin{table}[H]
\centering
\caption{\textbf{With the $60/7/10$ tree as a sixth action, \method{} exceeds every fixed action, including that tree, on every workload.} Primary campaign, Llama-3.1-8B; per-workload decode speedups for the threshold and input controls of Table~\ref{tab:drivers} and the pool extension.}
\label{tab:detail}
\small
\setlength{\tabcolsep}{5pt}
\begin{tabular}{@{}lrrrrr@{}}
\toprule
Workload & SuffixDecoding-style & Statistics only & States only & EAGLE-3 $60/7/10$ & \method{} (6) \\
\midrule

Delegate-52 & 1.98 & 2.28 & 2.56 & 1.21 & 2.69 \\

FineEdit & 4.95 & 5.05 & 5.65 & 1.38 & 5.87 \\

RepoBench & 1.85 & 1.97 & 2.08 & 0.96 & 2.16 \\

SWE-Bench & 1.93 & 1.90 & 2.08 & 1.89 & 2.14 \\

Magicoder & 3.16 & 3.30 & 3.23 & 3.27 & 3.30 \\

MBPP & 3.50 & 3.47 & 3.54 & 3.67 & 3.72 \\

BFCL & 1.33 & 1.42 & 1.59 & 1.05 & 1.64 \\

Spider & 2.02 & 1.98 & 2.08 & 2.06 & 2.11 \\

HotpotQA & 3.27 & 3.27 & 3.26 & 3.23 & 3.36 \\

MuSiQue & 1.69 & 1.83 & 1.90 & 1.38 & 1.94 \\

2WikiMHQA & 3.07 & 3.10 & 3.09 & 3.11 & 3.17 \\

InfiniteBench & 1.02 & 1.10 & 1.17 & 0.85 & 1.19 \\

CNN/DM & 2.53 & 2.50 & 2.49 & 2.55 & 2.58 \\

GovReport & 1.33 & 1.64 & 1.70 & 0.80 & 1.74 \\

Alpaca & 3.39 & 3.36 & 3.34 & 3.73 & 3.78 \\

MT-Bench & 3.27 & 3.27 & 3.30 & 3.46 & 3.50 \\

\midrule
Macro & 2.52 & 2.59 & 2.69 & 2.16 & 2.81 \\
\bottomrule
\end{tabular}
\end{table}

\begin{table}[!ht]
\centering
\caption{\textbf{Target states bring N-gram and the Draft LM into use.} Primary campaign, Llama; macro speedup ($\pm$ seed standard deviation) and committed-token shares (\%) at 10,000 training requests; all variants share the architecture, budget, loss, and refitting schedule. Target-only shares are below $0.05\%$.}
\label{tab:features}
\small
\setlength{\tabcolsep}{5pt}
\begin{tabular}{@{}lrrrrr@{}}
\toprule
Inputs & Speedup & N-gram & SAM & Draft LM & EAGLE-3 \\
\midrule
Prefix statistics & $2.59\pm0.02$ & 0.00 & 41.20 & 0.00 & 58.80 \\
Target states & $2.69\pm0.01$ & 4.50 & 31.90 & 12.60 & 51.00 \\
States + statistics & \textbf{2.75}$\pm0.01$ & 5.20 & 34.50 & 10.60 & 49.70 \\
\bottomrule
\end{tabular}
\end{table}

\begin{table}[H]
\centering
\caption{\textbf{The advantage of target states holds at every training budget.} Primary campaign, Llama; macro decode speedup when training on subsets of the existing labels (Figure~\ref{fig:representation}a).}
\label{tab:scaling}
\small
\begin{tabular}{@{}lrrrr@{}}
\toprule
Training requests & 640 & 2,500 & 5,000 & 10,000 \\
\midrule
Prefix statistics only & 2.54 & 2.58 & 2.59 & 2.59 \\
Target states + statistics & 2.64 & 2.70 & 2.73 & \textbf{2.75} \\
\bottomrule
\end{tabular}
\end{table}

\paragraph{Training recipe.}
Table~\ref{tab:drivers} reports the loss and refitting ablations. With one causal refitting round instead of two, speedup is $2.73\times$, so most of the refitting gain comes from the first round, consistent with correcting the mismatch between labeled prefixes and the decision points the policy reaches.

\paragraph{Held-out workloads.}
Each leave-one-workload-out predictor uses the main training recipe on the other fifteen workloads, with workload-agnostic costs, and is evaluated on the excluded workload's test requests. Aggregating these sixteen evaluations gives $2.59\times$, compared with $2.75\times$ for the within-distribution predictor. The held-out policy exceeds EAGLE-3 on fifteen workloads; Alpaca is the exception, with a 2.9\% relative deficit. Its largest deficit relative to workload-best fixed selection is 4.6\% on Magicoder. Representative speedups are shown in Table~\ref{tab:heldout}. This protocol tests transfer across workload sources rather than merely splitting requests within each source.

\begin{table}[H]
\centering
\caption{\textbf{Among representative workloads, holding the workload out of training costs most on the structured-output workloads BFCL and Spider.} Primary campaign; representative Llama workloads under leave-one-workload-out training. Both columns use the same test requests; the training population changes.}
\label{tab:heldout}
\small
\begin{tabular}{@{}lrr@{}}
\toprule
Workload & In-distribution training & Workload held out \\
\midrule
Delegate-52 & 2.68 & 2.55 \\
FineEdit & 5.85 & 5.62 \\
BFCL & 1.63 & 1.41 \\
Spider & 2.10 & 1.97 \\
\midrule
Sixteen-workload macro & 2.75 & 2.59 \\
\bottomrule
\end{tabular}
\end{table}

\paragraph{Prediction diagnostics.}
At test decision points reached by the Llama router, committed-length mean absolute errors are $0.58$, $1.73$, $1.06$, and $0.84$ tokens for N-gram, SAM, Draft LM, and EAGLE-3, respectively. The selected action agrees with the local hindsight reference on 66.8\% of blocks, and on 81.3\% of blocks its realized length and calibrated cost give a cost per token within 5\% of that reference. These are local decision diagnostics, distinct from the end-to-end speedup metric. An alternative rule minimizing $\widehat C_a-\widehat\rho\widehat L_a$, with $\widehat\rho$ a per-request running estimate of cost per token, reaches $2.76\times$. Its similar performance supports the simpler ratio rule.

\subsection{Restricted pools, lighter routers, and target states across settings}
\label{app:drivers}
SAM and EAGLE-3 commit 84\% of \method{}'s tokens (Table~\ref{tab:features}), so the choice between copying and neural drafting carries most of the gain, and a tuned rule might suffice for it. Table~\ref{tab:restricted} tests this by restricting the pool to target-only, SAM, and EAGLE-3 and retraining \method{} on that pool. Thresholds are tuned on validation data for each sampling setting, and the bandits are the eight BanditSpec variants of Appendix~\ref{app:online}. The learned router beats every threshold and every bandit at the recommended settings, and also at $T=1.0$ on both targets.

\begin{table}[H]
\centering\small
\caption{Restricted pool under sampling: target-only, SAM, and EAGLE-3. Each setting uses 1,600 test requests across 16 workloads and a 256-token cap. Values are macro decode speedups over the paired target-only baseline. \method{} is the retrained restricted-pool predictor. These are single timing runs.}
\label{tab:restricted}
\begin{tabular}{llrrr}
\toprule
Target & $(T,p,k)$ & Tuned threshold & Best bandit & \method{} \\
\midrule
Llama-3.1-8B & $(0.6,0.9,0)$ & 2.43 & 2.23 & 2.53 \\
Qwen3-8B & $(0.7,0.8,20)$ & 2.64 & 2.35 & 2.71 \\
Llama-3.1-8B & $(1.0,1.0,0)$ & 2.03 & 1.92 & 2.14 \\
Qwen3-8B & $(1.0,1.0,0)$ & 2.71 & 2.34 & 2.74 \\
\bottomrule
\end{tabular}
\end{table}

To separate the contribution of the predictor from that of the labels and the cost rule, Table~\ref{tab:lighter} trains simpler routers on the same labels and applies the same cost rule. Every one of them beats EAGLE-3 ($2.20\times$ on Qwen3-8B at $T=0.7$ and $2.13\times$ on Qwen3-32B), confirming that exact supervision and cost comparison carry most of the value; a per-block predictor with target states is the strongest.

\begin{table}[H]
\centering
\caption{\textbf{Every router built on the exact labels and the cost rule beats EAGLE-3, and the target-state predictor is the strongest.} Macro decode speedup on 16 workloads; all routers share labels, actions, and cost rule.}
\label{tab:lighter}
\small
\setlength{\tabcolsep}{8pt}
\begin{tabular}{@{}lrr@{}}
\toprule
Router & Qwen3-8B, $T=0.7$ & Qwen3-32B, greedy \\
\midrule
Fixed EAGLE-3 & 2.20 & 2.13 \\
Running average of each action's payoff & 2.28 & 2.26 \\
Best fixed action per workload, selected on validation & 2.45 & 2.39 \\
Gradient-boosted trees, prefix statistics & 2.49 & 2.35 \\
MLP, prefix statistics & 2.61 & 2.51 \\
\method{} (target states + prefix statistics) & \textbf{2.73} & \textbf{2.66} \\
\bottomrule
\end{tabular}
\end{table}

Table~\ref{tab:states-settings} compares the statistics-only predictor with \method{} in five settings. Target states add 4.6--6.2\% in four of them, from 8B to 70B, and match the statistics-only predictor at Llama $T=0.6$. Figure~\ref{fig:representation} and Tables~\ref{tab:features} and~\ref{tab:scaling} show how target states change action use and how the advantage depends on the training budget in the primary campaign.

\begin{table}[H]
\centering
\caption{\textbf{Target states add a consistent increment from 8B to 70B.} Macro decode speedup; each row is one campaign with shared labels, architecture, and cost rule.}
\label{tab:states-settings}
\small
\setlength{\tabcolsep}{8pt}
\begin{tabular}{@{}lrrr@{}}
\toprule
Target, setting & Prefix statistics only & + Target states & Change \\
\midrule
Llama-3.1-8B, greedy (primary) & 2.59 & \textbf{2.75} & +6.2\% \\
Qwen3-8B, $T=0.7$ & 2.61 & \textbf{2.73} & +4.6\% \\
Qwen3-32B, greedy & 2.51 & \textbf{2.66} & +6.0\% \\
Llama-3.3-70B, greedy & 3.40 & \textbf{3.61} & +6.2\% \\
Llama-3.1-8B, $T=0.6$ & \textbf{2.53} & 2.52 & $-0.4\%$ \\
\bottomrule
\end{tabular}
\end{table}

\subsection{Selection opportunity at workload, request, and block scale}
\label{app:selection-levels}
Table~\ref{tab:selection-levels} gives a supplemental Llama diagnostic of the granularity of selection. Workload-best fixed chooses one fixed action per workload; request-best fixed chooses the fastest complete fixed-action run independently for every request with hindsight and pays no selection overhead. For fixed-run times $T_{i,a}$, these comparators have workload costs $\min_a\sum_{i\in w}T_{i,a}$ and $\sum_{i\in w}\min_a T_{i,a}$, respectively, including target-only among the available actions.

\begin{table}[H]
\centering
\caption{\textbf{Block-level routing exceeds even the best fixed action chosen per request in hindsight.} Primary campaign, Llama; router gain is the mean of workload-relative gains, not a ratio of macro means. Hindsight choices pay no selection overhead.}
\label{tab:selection-levels}
\small
\setlength{\tabcolsep}{8pt}
\begin{tabular}{@{}lrr@{}}
\toprule
Policy & Macro speedup & Router gain \\
\midrule
Global fixed EAGLE-3 & 2.117 & +50.68\% \\
Workload-best fixed & 2.526 & +9.56\% \\
Request-best fixed & 2.679 & +2.10\% \\
\method{} block routing & \textbf{2.750} & --- \\
Local hindsight reference & 3.079 & --- \\
\bottomrule
\end{tabular}
\end{table}

Request-level heterogeneity explains a substantial fraction of the available routing gain, while block-level routing retains additional local opportunity. This hindsight diagnostic asks how close the best fixed action per request could get; the learned route-once control in Table~\ref{tab:drivers} instead asks whether the router can reuse its first prediction for the whole request. \method{} supplies one learned payoff interface for variation across requests and within a continuation.

\subsection{Sensitivity to action availability}
\label{app:masks}
A deployed action may become unavailable. We mask one output at serving time while leaving the payoff predictor unchanged (Table~\ref{tab:action-masks}). Target-only remains available, and the workload-best fixed comparator is recomputed over the available pool. This tests the existing predictor under a changed inventory, not a retrained smaller pool.

\begin{table}[H]
\centering
\caption{\textbf{Action value is unequal: masking N-gram barely matters, while masking SAM or EAGLE-3 costs much more.} Primary campaign, Llama; one action masked at serving time with an unchanged predictor. Masked routers use their own target-only normalization, so these are descriptive cross-run comparisons.}
\label{tab:action-masks}
\small
\setlength{\tabcolsep}{7pt}
\begin{tabular}{@{}lrrr@{}}
\toprule
Available pool & Router macro & Workload-best fixed & Mean gain \\
\midrule
Full pool & 2.7505 & 2.5261 & +9.56\% \\
Without N-gram & 2.7495 & 2.5261 & +9.23\% \\
Without Draft LM & 2.7222 & 2.5220 & +7.88\% \\
Without SAM & 2.5636 & 2.3504 & +11.63\% \\
Without EAGLE-3 & 1.9534 & 1.8716 & +4.40\% \\
\bottomrule
\end{tabular}
\end{table}

Action value is highly nonuniform. N-gram is nearly redundant in aggregate in this pool; removing Draft LM produces a modest measured reduction, while removing SAM or EAGLE-3 is much more consequential. These differences also show why token shares are not marginal speedup contributions.

\subsection{Within-generation routing traces}
\label{app:traces}
\begin{figure}[H]
\centering
\includegraphics[width=\linewidth]{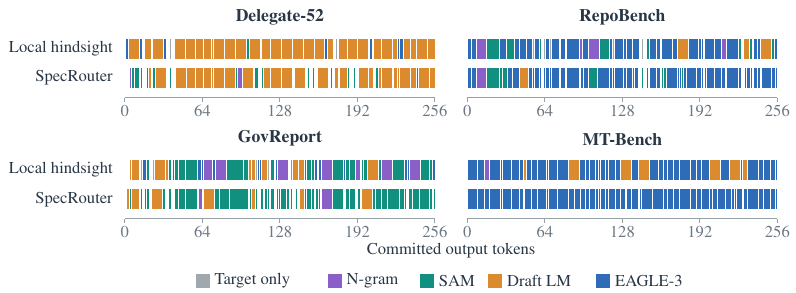}
\caption{\textbf{Actions selected as the continuation evolves.} The local hindsight reference and \method{} are shown for four illustrative Llama requests. Horizontal extent denotes committed output tokens; color denotes the selected action.}
\label{fig:switching}
\end{figure}

Figure~\ref{fig:switching} shows selected blocks on four example requests, comparing \method{} with the local hindsight reference. The examples visualize decisions at successive committed prefixes; the route-once control in Table~\ref{tab:drivers} quantifies the benefit of repeated selection.

\section{Online Selection and Expert-Pool Comparison}
\label{app:online}
\subsection{Matched five-action comparison}
Every policy in Table~\ref{tab:matched-selectors} is remeasured together on Llama-3.1-8B using the same five-action executor, action implementations, and sixteen workload types. This is a separate matched campaign: its fixed-action and router values are not spliced into Table~\ref{tab:main}. UCB and EXP3 use the published BanditSpec equations \citep{hou2025banditspec}, with committed length as reward, $\delta=0.5$, maximum speculation-length parameter 32, random seed 42, and statistics reset at each request.

\begin{table}[H]
\centering
\caption{\textbf{In the matched five-action campaign, both bandits fall below fixed EAGLE-3, while \method{} exceeds it.} Online-selection campaign, Llama-3.1-8B; macro decode speedup, all policies remeasured together (four decimals).}
\label{tab:matched-selectors}
\small
\setlength{\tabcolsep}{12pt}
\begin{tabular}{@{}lr@{}}
\toprule
Policy & Macro speedup \\
\midrule
Target only & 1.0000 \\
N-gram & 1.2823 \\
Draft LM & 1.5689 \\
SAM & 1.6525 \\
EAGLE-3 & 2.1586 \\
UCB & 1.7969 \\
EXP3 & 1.7337 \\
\method{} & \textbf{2.7714} \\
Local hindsight reference & 3.0851 \\
\bottomrule
\end{tabular}
\end{table}

These acceptance-oriented, request-reset policies recover less of the measured opportunity than the state-conditioned payoff predictor in this executor. Their arm-selection logs show why (Table~\ref{tab:bandit-shares}): each spreads its blocks almost evenly across the five actions and gives the largest share to the Draft LM, which commits the most tokens per block under their choices but also takes about twice as long per block as EAGLE-3.

\begin{table}[H]
\centering
\caption{\textbf{With per-request resets, UCB and EXP3 spread their blocks almost evenly over the five actions and favor the expensive Draft LM.} Online-selection campaign, Llama; shares of routed blocks pooled over workloads, from the run's action-usage logs. Last two rows: UCB's tokens per block and mean block time by action.}
\label{tab:bandit-shares}
\small
\setlength{\tabcolsep}{6pt}
\begin{tabular}{@{}lrrrrr@{}}
\toprule
& Target only & N-gram & SAM & Draft LM & EAGLE-3 \\
\midrule
UCB, share of blocks (\%) & 17.2 & 18.5 & 18.9 & 24.3 & 21.2 \\
EXP3, share of blocks (\%) & 18.3 & 19.5 & 19.4 & 22.0 & 20.8 \\
\method{}, share of blocks (\%) & 0.1 & 3.9 & 50.8 & 6.5 & 38.7 \\
\midrule
UCB, committed tokens per block & 1.00 & 2.04 & 3.05 & 5.05 & 3.77 \\
UCB, mean block time (ms) & 39.9 & 57.0 & 42.5 & 134.7 & 66.4 \\
\bottomrule
\end{tabular}
\end{table}

\paragraph{Throughput reward and carried statistics.}
The committed-length reward ignores cost, which is why UCB and EXP3 favor the Draft LM. BanditSpec also defines a throughput reward, committed tokens per second, that accounts for cost, and resetting statistics at every request discards what was learned on earlier requests. We therefore evaluate eight variants: UCB and EXP3, each with the committed-length or the throughput reward, and each with statistics reset per request or carried across a workload. Under the recommended sampling settings, the best of the eight (UCB with the throughput reward and carried statistics) reaches $1.84\times$ on Llama-3.1-8B and $1.67\times$ on Qwen3-8B, below fixed EAGLE-3 ($2.03\times$ and $2.20\times$) and \method{} ($2.56\times$ and $2.82\times$). A context-free bandit's arms are fixed drafters, so at best it converges to the best fixed drafter for its traffic; that ceiling, chosen per workload or per request in hindsight and without exploration, is $2.53\times$ or $2.68\times$ against \method{}'s $2.75\times$ in the primary campaign (Table~\ref{tab:selection-levels}).

\paragraph{HedgeSpec in the five-action pool.}
HedgeSpec's full-information updates evaluate all drafters on the verified tokens; lightweight EAGLE prefills make this inexpensive \citep{liu2026notabandit}. Feedback for copying and the Draft LM needs action-specific implementations, and running every proposal would add drafting costs and be an unfair proxy. We therefore compare with HedgeSpec on its own EAGLE expert pool.

\subsection{Specialist EAGLE expert pool}
The expert-pool comparison uses HedgeSpec's released EAGLE checkpoints and seven-domain data. Training uses 560 requests (448 fitting and 112 validation), with 280 test requests. The payoff outputs correspond to the experts plus target-only. HedgeSpec follows its published algorithm and released implementation. The domain-matched expert uses domain identity, while the router selects from target-state payoff predictions without domain labels at inference.

\paragraph{End-to-end comparison.} We run both methods end to end, including the router's controller and the catch-up of inactive experts, at batch size one with Llama-3.1-8B in FP16 on the 280 test prompts over HedgeSpec's seven released experts (Table~\ref{tab:hedgespec-live}). HedgeSpec runs its public code with its stopping rule changed to stop exactly at the output cap, and both systems use a $60/7/10$ tree for every expert. Speedups are request-inclusive, and each runtime is normalized to its own paired autoregressive baseline. We report both a 256-token cap, matching the main evaluation, and the 512-token cap of HedgeSpec's evaluation protocol.

\begin{table}[H]
\centering
\caption{\textbf{Executed end to end, \method{} beats HedgeSpec at both output caps and comes within 2.2\% of the domain-matched expert.} Expert-pool campaign: Llama-3.1-8B, 280 prompts over seven domains; request-inclusive speedup. Both systems use a $60/7/10$ tree for all seven experts, in FP16 at batch size one; each runtime is normalized to its own autoregressive baseline.}
\label{tab:hedgespec-live}
\small
\setlength{\tabcolsep}{8pt}
\begin{tabular}{@{}lrrr@{}}
\toprule
Output cap & HedgeSpec & \method{} & \shortstack{Domain-matched expert\\(uses domain labels)} \\
\midrule
256 tokens & 3.68 & \textbf{4.14} & 4.22 \\
512 tokens & 3.79 & \textbf{4.16} & 4.26 \\
\bottomrule
\end{tabular}
\end{table}

Tables~\ref{tab:expert-native-256} and~\ref{tab:expert-native-512} break the end-to-end comparison down by domain at both output caps. \method{} leads HedgeSpec in all seven domains at both caps, and on average it comes within 2.2\% of the domain-matched expert, which uses domain labels.

\begin{table}[H]
\centering
\caption{\textbf{\method{} leads HedgeSpec in every domain (256-token cap).} Expert-pool campaign: Llama-3.1-8B, A40 FP16, batch size one, 280 matched requests (40 per domain), 256-token cap. Request-inclusive speedup; each runtime is normalized to its own autoregressive baseline. All seven experts use 60/7/10 trees in both runtimes.}
\label{tab:expert-native-256}
\begin{tabular}{lrrr}
\toprule
Domain & HedgeSpec & \method{} & Domain-matched expert \\
\midrule
Python & 3.86 & 4.28 & 4.43 \\
Math & 3.94 & 4.45 & 4.59 \\
Biology & 3.79 & 4.23 & 4.25 \\
Chemistry & 3.70 & 4.23 & 4.29 \\
MedQA & 3.38 & 3.82 & 3.94 \\
CNN/DM & 2.61 & 3.08 & 3.13 \\
SQL & 4.45 & 4.86 & 4.91 \\
Mean & 3.68 & 4.14 & 4.22 \\
\bottomrule
\end{tabular}
\end{table}

\begin{table}[H]
\centering
\caption{\textbf{\method{} leads HedgeSpec in every domain (512-token cap).} Expert-pool campaign: Llama-3.1-8B, A40 FP16, batch size one, 280 matched requests (40 per domain), 512-token cap. Request-inclusive speedup; each runtime is normalized to its own autoregressive baseline. All seven experts use 60/7/10 trees in both runtimes.}
\label{tab:expert-native-512}
\begin{tabular}{lrrr}
\toprule
Domain & HedgeSpec & \method{} & Domain-matched expert \\
\midrule
Python & 3.97 & 4.27 & 4.42 \\
Math & 4.10 & 4.54 & 4.68 \\
Biology & 3.85 & 4.18 & 4.20 \\
Chemistry & 3.90 & 4.33 & 4.43 \\
MedQA & 3.47 & 3.85 & 3.95 \\
CNN/DM & 2.65 & 3.07 & 3.13 \\
SQL & 4.59 & 4.90 & 4.98 \\
Mean & 3.79 & 4.16 & 4.26 \\
\bottomrule
\end{tabular}
\end{table}

\section{Proposal Semantics and Deployment Transfer}
\label{app:fidelity}
Payoff transfer assumes that each action proposes the continuation described by its labels and that verification preserves the target's greedy decisions. The eager batched executor of the deployment campaign (Section~\ref{sec:setup}) passed proposal-equivalence checks in every tested deployment. Table~\ref{tab:transfer} gives all transfer controls behind Figure~\ref{fig:transfer}. At A40, batch size~16, \method{} with A40/B1 costs commits 78\% of tokens through EAGLE-3, versus 69\% at batch size one; recalibrating its costs adds 3.8\% speedup there. With recalibrated costs, 83\% of tokens come from SAM, 13\% from EAGLE-3, 3\% from target-only, and 1\% from N-gram, close to the local hindsight reference (75\% SAM and 14\% EAGLE-3).

\begin{table}[!ht]
\centering
\caption{\textbf{With identical predictor weights in all six settings, \method{} is fastest in every deployment with either cost fit.} Deployment campaign: pooled request-inclusive speedup over target-only at the same GPU and batch size. The SuffixDecoding-style threshold is frozen at A40/B1 or retuned per setting with a target-only fallback.}
\label{tab:transfer}
\small
\setlength{\tabcolsep}{5pt}
\begin{tabular}{@{}lrrrrrr@{}}
\toprule
& & & \multicolumn{2}{c}{SuffixDecoding-style} & \multicolumn{2}{c}{\method{}} \\
\cmidrule(lr){4-5}\cmidrule(l){6-7}
Setting & \shortstack{Best\\fixed} & \shortstack{Frozen\\EAGLE-3} & Frozen & Retuned & \shortstack{A40/B1\\costs} & Recalibrated \\
\midrule
A40 / B1 & 1.83 & 1.83 & 2.07 & 2.07 & \textbf{2.34} & \textbf{2.34} \\
A40 / B4 & 1.27 & 1.27 & 1.44 & 1.46 & 1.62 & \textbf{1.63} \\
A40 / B16 & 1.00 & 0.78 & 0.90 & 1.01 & 1.04 & \textbf{1.08} \\
H200 / B1 & 2.15 & 2.15 & 2.38 & 2.40 & \textbf{2.53} & 2.52 \\
H200 / B4 & 1.58 & 1.58 & 1.73 & 1.75 & 1.87 & \textbf{1.91} \\
H200 / B16 & 1.00 & 0.81 & 0.93 & 1.01 & 1.04 & \textbf{1.08} \\
\bottomrule
\end{tabular}
\end{table}
\subsection{Serving under latency targets}
\label{app:slo}
We evaluate Llama-3.1-8B on an A40 in a synchronous batched executor with one action per batch block (Equation~\ref{eq:batch}); each policy generates its own outputs. Test requests (up to 50 per workload) are stratified by length and split before measurement at 2,048 tokens into 503 short-context and 267 long-context requests, with outputs capped at 128 tokens. Each policy is measured at batch sizes 1, 2, 4 and multiples of 8 up to its memory limit, determined as the largest batch that completes without running out of memory: on short contexts, 70 for target-only, N-gram and SAM, 55 for EAGLE-3 $32/8/4$, and 66 for the other EAGLE-3 configurations and \method{}; on long contexts, 13 for target-only, N-gram and SAM, and 10 for the EAGLE-3 configurations and \method{}. Every point is measured in three timing runs; we report mean request-inclusive throughput with a two-sided Student-$t$ 95\% interval. A policy meets a p90 TPOT limit (25, 50 or 100\,ms, fixed before measurement) when the mean of its three per-run p90 values is within the limit, and it is credited with the highest mean throughput among such batch sizes. No policy meets 25\,ms on long contexts, so Table~\ref{tab:slo} omits that setting.

The eight fixed policies are target-only, N-gram, SAM, EAGLE-3 trees $32/8/4$, $16/4/4$, and $6/3/2$ (top-$k$ 2), and EAGLE-3 chains $5/5/1$ and $3/3/1$ (top-$k$ 1). \method{} routes over all eight. Its original payoff heads are unchanged, and each added EAGLE-3 configuration contributes one new head; labeling the four added configurations took 7.4 GPU-hours on 2,500 training requests, and training their heads took 11 seconds in total. Each action's cost is profiled offline by batch size and average batch context, in buckets from 0.5K to 8K tokens.

Two details of the batched executor matter when requests share an action. Requests that have finished submit empty drafts, so they do not widen the shared verification step; this applies to fixed SAM and N-gram as well. For \method{}, the first decision in each batch is fixed to EAGLE-3 $6/3/2$ to initialize its cache; this startup block and its full cost are included in the measurement. Fixed policies run their specified action throughout.

Table~\ref{tab:slo} reports the results. Every fixed policy fails at least one limit at every measured batch size, while \method{} meets all five. \method{} is ahead of the fastest fixed policy on short contexts at 25\,ms (+5.0\%) and on long contexts at 50\,ms (+1.5\%) and 100\,ms (+0.8\%), and within 3.5\% on short contexts at 50 and 100\,ms; its 95\% interval overlaps the fastest fixed policy's in every setting. The fastest fixed policy itself changes with the setting: EAGLE-3 $16/4/4$ or $6/3/2$ on short contexts, SAM on long contexts. At matched batch sizes, \method{} is ahead of the fastest fixed configuration at 7 of 15 batch sizes and within 3.9\% at the rest. Its shared choice follows the traffic: on short contexts, EAGLE-3 $16/4/4$ is its most frequent action up to batch size 8 and $6/3/2$ from 16 upward; on long contexts, it selects SAM for 63--78\% of blocks.

\begin{table}[H]
\centering
\caption{\textbf{Every fixed policy fails at least one latency limit; \method{} meets all five and leads the fastest fixed policy in three.} Llama-3.1-8B on an A40, synchronous batches. Mean request-inclusive throughput (tokens/s) with Student-$t$ 95\% intervals over three timing runs, at each policy's best batch size within the p90 TPOT limit. Short contexts: 503 requests; long: 267; 128-token cap. ``Fails'': no measured batch size meets the limit. The fastest fixed policy in each setting is underlined.}
\label{tab:slo}
\footnotesize
\setlength{\tabcolsep}{4pt}
\renewcommand{\arraystretch}{1.15}
\begin{tabular}{@{}lrrrrr@{}}
\toprule
& \multicolumn{3}{c}{Short contexts} & \multicolumn{2}{c}{Long contexts} \\
\cmidrule(lr){2-4}\cmidrule(l){5-6}
p90 TPOT limit & 25\,ms & 50\,ms & 100\,ms & 50\,ms & 100\,ms \\
\midrule
Target-only & fails & \slocell{34.54}{2}{33.97}{35.12} & \slocell{74.73}{8}{73.86}{75.61} & \slocell{14.85}{1}{14.63}{15.07} & \slocell{24.71}{4}{24.24}{25.17} \\
N-gram & fails & \slocell{39.77}{2}{35.36}{44.18} & \slocell{53.73}{4}{47.18}{60.28} & fails & \slocell{16.18}{1}{14.06}{18.31} \\
SAM & fails & \slocell{63.66}{4}{59.95}{67.37} & \slocell{83.89}{8}{78.82}{88.96} & \slocell{\underline{20.09}}{1}{19.59}{20.60} & \slocell{\underline{28.79}}{4}{27.76}{29.81} \\
EAGLE-3 $32/8/4$ & \slocell{75.88}{2}{73.82}{77.94} & \slocell{123.54}{8}{120.92}{126.16} & \slocell{134.07}{16}{128.38}{139.75} & fails & \slocell{13.50}{1}{13.18}{13.83} \\
EAGLE-3 $16/4/4$ & \slocell{\underline{78.71}}{2}{76.44}{80.97} & \slocell{\underline{143.01}}{8}{142.53}{143.50} & \slocell{164.94}{24}{158.72}{171.16} & fails & \slocell{19.71}{2}{19.43}{20.00} \\
EAGLE-3 $6/3/2$ & \slocell{74.52}{2}{73.39}{75.66} & \slocell{140.27}{8}{135.33}{145.21} & \slocell{\underline{173.61}}{24}{164.91}{182.30} & fails & \slocell{20.31}{2}{20.05}{20.56} \\
EAGLE-3 $5/5/1$ & \slocell{45.35}{1}{42.39}{48.32} & \slocell{123.21}{8}{120.53}{125.89} & \slocell{165.41}{24}{156.95}{173.86} & fails & \slocell{18.73}{2}{18.12}{19.35} \\
EAGLE-3 $3/3/1$ & fails & \slocell{115.72}{8}{114.77}{116.67} & \slocell{138.96}{16}{138.12}{139.80} & fails & \slocell{19.95}{2}{19.72}{20.19} \\
\method{} & \slocell{82.61}{2}{78.83}{86.39} & \slocell{141.29}{8}{133.41}{149.17} & \slocell{167.53}{24}{158.07}{176.98} & \slocell{20.40}{1}{19.85}{20.95} & \slocell{29.03}{4}{28.08}{29.98} \\
\midrule
\begin{tabular}[c]{@{}l@{}}\method{} vs.\\fastest fixed\end{tabular} & $+5.0\%$ & $-1.2\%$ & $-3.5\%$ & $+1.5\%$ & $+0.8\%$ \\
\bottomrule
\end{tabular}
\end{table}

\subsection{Memory and prefill--decode disaggregation}
\label{app:memory}
Resident drafters use GPU memory that would otherwise hold KV cache. Table~\ref{tab:kv} reports the maximum batch size on one A40 at 2K and 8K context without paging. The capacity cost comes entirely from the standalone draft model's weights and KV cache. A lean pool of target-only, SAM, and EAGLE-3 has exactly EAGLE-3's capacity and keeps 98.5--99\% of the full router's speed ($2.76\times$ versus EAGLE-3's $2.17\times$ on Llama-3.1-8B; $2.92\times$ versus $2.30\times$ on Qwen3-8B), so memory-bound deployments obtain \method{}'s gain at no capacity cost.

\begin{table}[H]
\centering
\caption{\textbf{The lean pool has exactly EAGLE-3's KV capacity.} Maximum batch size on one A40 at 2K\,/\,8K context, without paging.}
\label{tab:kv}
\small
\setlength{\tabcolsep}{8pt}
\begin{tabular}{@{}lrrr@{}}
\toprule
Target & EAGLE-3 only & \shortstack{Lean pool\\(target-only, SAM, EAGLE-3)} & Full pool \\
\midrule
Llama-3.1-8B & 56 / 14 & 56 / 14 & 44 / 11 \\
Qwen3-8B & 51 / 13 & 51 / 13 & 34 / 8 \\
\bottomrule
\end{tabular}
\end{table}

Disaggregated serving runs prefill and decode on separate GPUs \citep{zhong2024distserve}, so any per-request router state must be transferred between them. With prefill on one GPU and decode on another in the same host, \method{}'s decode speedup is unchanged ($2.77$--$2.78\times$ versus $2.78\times$ colocated). The first committed block arrives 9--15\,ms later, about 1\% of request latency, and the router adds about 7\,MiB of state per request to the transfer.
\end{document}